\documentclass[conference]{IEEEtran}
\IEEEoverridecommandlockouts
\usepackage{cite}
\usepackage{amsmath,amssymb,amsfonts}
\usepackage{algorithmic}
\usepackage{graphicx}
\usepackage{textcomp}
\usepackage{xcolor}
\usepackage{url}
\usepackage{booktabs}
\usepackage{multirow}
\usepackage{graphicx}
\usepackage[caption=false,font=normalsize,labelfont=rm,textfont=rm]{subfig}
\newcommand{\crps}[2]{#1{\tiny\,\(\pm\)\,#2}}
\newcommand{\best}[2]{\textbf{#1}{\tiny\,\(\pm\)\,#2}}
\newcommand{\second}[2]{\underline{#1}{\tiny\,\(\pm\)\,#2}}
\newcommand{\auxres}[2]{#1{\tiny\,\(\pm\)\,#2}}

\def\BibTeX{{\rm B\kern-.05em{\sc i\kern-.025em b}\kern-.08em
    T\kern-.1667em\lower.7ex\hbox{E}\kern-.125emX}}

\begin{document}

\title{SHAPE: Shift-Aware Preference Alignment for Probabilistic Time Series Forecasting
}

\author{
\IEEEauthorblockN{
Xiaoyang Li\textsuperscript{1},
%michael: pls check whether to put Wei Emma Zhang。 
Wei Emma Zhang\textsuperscript{1},
Guodong Long\textsuperscript{2},
Hua Wang\textsuperscript{3},
and Quan Z. Sheng\textsuperscript{4}
}

\IEEEauthorblockA{
\textsuperscript{1}\textit{Adelaide University}, Adelaide, Australia\\
\textsuperscript{2}\textit{University of Technology Sydney}, Sydney, Australia\\
\textsuperscript{3}\textit{Victoria University}, Melbourne, Australia\\
\textsuperscript{4}\textit{Beijing Normal-Hong Kong Baptist University}, Zhuhai, China\\
\{xiaoyang.li01,wei.e.zhang\}@adelaide.edu.au,
guodong.long@uts.edu.au\\
hua.wang@vu.edu.au,
michaelsheng@bnbu.edu.cn
}
}

\maketitle

\begin{abstract}
Probabilistic time series forecasting (PTSF) is critical for risk-sensitive applications, as it aims to provide accurate predictions with reliable uncertainty estimates.
However, real-world PTSF often faces distribution shift, where future temporal dynamics deviate from historical observations, making it difficult for predictive distributions to remain both accurate and calibrated.
Recent conditional diffusion models address distribution shift by adapting conditioning mechanisms, denoising priors, or terminal distributions. Yet their standard supervised denoising objectives primarily specify what the model should fit and provide limited guidance on which shifted predictive modes to discourage. 
To address this issue, we rethink distribution shift in PTSF from a preference alignment perspective and propose SHAPE, a novel \underline{SH}ift-\underline{A}ware \underline{P}r\underline{E}ference alignment framework.
By learning preference signals between ground-truth future time series and distribution-shifted alternatives, the framework optimizes a reference-anchored preference objective derived from direct preference optimization.
% It further decomposes the preference signal into patch-wise objectives weighted by local non-stationarity, providing fine-grained guidance for temporally localized shifts.
It further decomposes the preference signal into patch-wise objectives to provide fine-grained guidance for mitigating temporally localized shifts.
%The framework 
SHAPE requires only a pretrained conditional diffusion forecaster and introduces no additional candidate generation or pair construction at test time.
Our extensive experiments on nine real-world multivariate forecasting benchmarks show that SHAPE achieves the best CRPS (continuous ranked probability score) on seven datasets, with particularly consistent gains under high-shift regimes.
\end{abstract}


\section{Introduction}
Probabilistic time series forecasting (PTSF) aims to model the predictive distribution of future observations, supporting both accurate point prediction and uncertainty quantification for risk-sensitive applications such as energy scheduling, traffic management, and weather forecasting \cite{liu2025towards,an2025spatio,price2025probabilistic}. 
% An effective predictive distribution should be accurate, calibrated, and sharp: its central tendency should capture the future evolution of the series, while its dispersion should reflect data variability without being unnecessarily wide.
Recently, diffusion models have emerged as a promising framework for PTSF, as their iterative denoising process offers a flexible way to approximate complex predictive distributions without restrictive parametric likelihood assumptions~\cite{liu2025diffugc,tang2025empowering, DBLP:journals/csur/YangJWZLMWLYXPW26,DBLP:conf/iclr/YuanQ24}.

One central challenge in PTSF is {\em distribution shift}, in which non-stationary changes in trend, seasonality, or temporal dependencies alter the predictive distribution of future trajectories~\cite{DBLP:conf/icml/LiuWHL0BX25,DBLP:conf/aaai/KimKMY25}.
Such shifts can make it difficult to preserve the accuracy and sharpness of distributions under shifted regimes~\cite{tayal2024exotst,DBLP:conf/icdm/NaKK25}.
To improve robustness under distribution shift, recent diffusion-based models have explored several strategies, including adapting the diffusion prior or terminal distribution~\cite{DBLP:conf/icml/YeXG25}, normalizing denoising inputs or latent representations~\cite{DBLP:conf/iclr/LiZYLZ025}, and designing conditioning mechanisms that better encode evolving temporal contexts~\cite{DBLP:conf/iclr/ShenCK24}. 

\begin{figure}[!tbp]
\centering
\subfloat[]{
    \includegraphics[width=0.49\columnwidth]{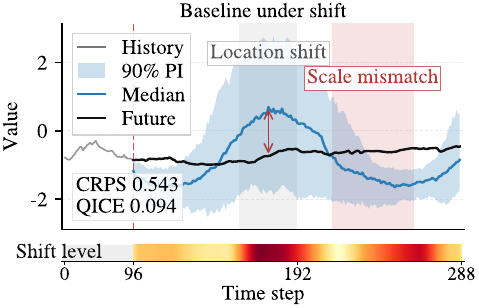}
    \label{intro_baseline}
}
\subfloat[]{
    \includegraphics[width=0.49\columnwidth]{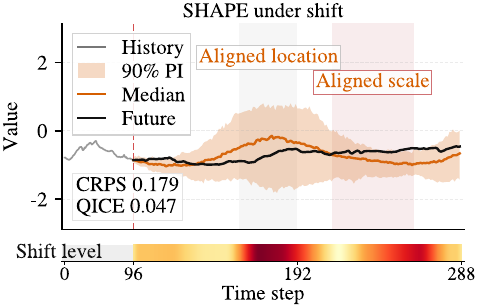}
}
\caption{Systematic forecast failures under distribution shift and the effect of SHAPE. The heat band below each forecast window denotes the local patch-wise shift level.
(a) Under such a shift, the baseline diffusion forecaster D$^3$U~\cite{DBLP:conf/iclr/LiZYLZ025} produces a predictive distribution with location bias and scale mismatch relative to the observed future.
(b) SHAPE yields a better aligned predictive distribution, reducing both location and scale errors under distribution shift.}
\label{fig:weather_intro_figure1}
\vspace{-4mm}
\end{figure}

Despite these advances, existing diffusion-based models primarily address distribution shift through architectural design, while still relying on standard supervised denoising objectives~\cite{ding2026simdiff}.
% Such objectives provide positive supervision on observed futures, but do not explicitly indicate which plausible forecast modes should be discouraged under shift~\cite{rishi2025conditional,zhangmmpd,li2026ccdm}.
%While 
Although these objectives offer
supervision based on ground-truth futures, they do not explicitly penalize shift-induced forecasting failures~\cite{rishi2025conditional,zhangmmpd,li2026ccdm}.
Consequently, a diffusion forecaster may generate samples that are poorly aligned with the shifted predictive distribution.
As illustrated in Figure~\ref{fig:weather_intro_figure1}, such misalignment 
% can arise under train-test distribution shift and 
often appears as location bias or scale mismatch, with forecast samples centered away from the observed future or becoming under-/over-dispersed.

% Mainstream methods still rely on standard denoising objectives that encourage the denoising process to fit observed future trajectories, thereby providing positive supervision on what the forecast distribution should fit \cite{rishi2025conditional,zhangmmpd,li2026ccdm}. However, these objectives provide limited guidance on what the model should avoid when distribution shifts occur. In shifted regimes, temporal patterns that are informative during training may become misleading for the future horizon. As a result, the model may generate forecast samples that remain plausible under historical dynamics but are poorly aligned with the shifted target distribution. 
% As illustrated in Figure~\ref{fig:weather_intro_figure1}, such misalignment often appears as location or scale mismatch, where the predictive distribution is either centered away from the realized future or becomes under-/over-dispersed. These failure cases are not merely prediction errors; they reveal systematic biases of diffusion forecasters under distribution shift. 
% diffusion forecasters or diffusion models
% (and suggest the need for training signals that explicitly distinguish desirable forecasts from representative failures.)

These failures are not merely isolated prediction errors; they expose systematic distributional biases that standard denoising objectives do not directly penalize.
This motivates a comparative training signal beyond ground-truth reconstruction: the forecaster needs to learn not only which futures to fit, but also which shifted forecast patterns to discourage during training. 

Direct Preference Optimization (DPO)~\cite{DBLP:conf/nips/RafailovSMMEF23} provides a natural reference-anchored framework for such preference learning by favoring preferred outputs over dispreferred alternatives while anchoring the optimization to a frozen copy of the original model.
However, directly applying DPO to diffusion-based PTSF is nontrivial for two reasons. 
First, preference pairs are not directly available in PTSF: each training case provides historical observations and a ground-truth future (i.e., the preferred sample), but not a corresponding dispreferred forecast. 
The key difficulty is to define a dispreferred sample that represents a systematic shift-induced failure while remaining consistent with the diffusion denoising trajectory.
Directly sampled forecasts may reflect stochastic noise, phase variation, or incidental errors rather than shift-specific failures, whereas purely hand-crafted negatives may be inconsistent with the diffusion denoising trajectory.
Second, distributional misalignment in time series can be temporally localized, so a single horizon-level preference signal may obscure local failures and impose misleading signals on well-aligned intervals.

To address these challenges, we propose SHAPE, a shift-aware preference alignment framework for diffusion-based probabilistic time series forecasting. 
SHAPE first constructs preference pairs tailored to each historical context, with the observed future preferred over alternatives exhibiting location or scale failures.
It then applies patch-wise preference supervision, allowing localized shift patterns to guide training rather than imposing a single sequence-level preference over the entire horizon.
Finally, inspired by Direct Preference Optimization (DPO)~\cite{DBLP:conf/nips/RafailovSMMEF23}, SHAPE post-trains the diffusion forecaster with a reference-anchored objective that favors ground-truth futures over shift-induced failure modes while keeping the aligned model close to the base forecaster.

% Our key insight is that shift-induced failures are not merely errors to be measured, but also informative signals indicating which forecast patterns should receive lower preference during training. Under distribution shift, robust probabilistic forecasting requires a training signal that explicitly distinguishes forecasts aligned with observed futures from representative failure samples exhibiting systematic location or scale mismatch. This naturally suggests a preference-based formulation, where the model is optimized to prefer chosen forecasts over rejected ones rather than learning only from positive supervision.

% Motivated by this insight, we propose SHAPE, a Shift-Aware Preference Alignment framework for probabilistic time series forecasting with conditional diffusion models. SHAPE constructs preference pairs tailored to distribution shift, where chosen samples are aligned with observed future trajectories and rejected samples represent shift-induced failure modes such as location bias and scale mismatch. Inspired by Direct Preference Optimization (DPO), SHAPE aligns a trainable diffusion forecaster initialized from the base model by increasing the relative preference of chosen forecasts over rejected failure samples, while reference anchoring regularizes the aligned model toward the base forecaster.
Our main contributions are summarized as follows:
\begin{itemize}
    % \item We introduce a preference-alignment perspective for diffusion-based PTSF under distribution shift. The key idea is to use shift-induced forecasting failures as training signals that complement supervised fitting with explicit preference guidance against distributional failure modes.
\item We introduce a preference-alignment perspective for diffusion-based PTSF under distribution shift.
% The key idea is to derive preference signals from shift-induced forecasting failures, complementing supervised fitting with explicit guidance against distributional failure modes.
The key idea is to use shift-induced forecasting failures to provide explicit preference signals complementary to standard supervised denoising training.
    % \item We propose SHAPE, a shift-aware preference alignment framework for probabilistic time series forecasting. SHAPE constructs shift-aware preference pairs that favor observed futures over plausible shift-induced failure cases, and uses them as DPO-style signals to align the diffusion forecaster with observed futures while moving away from such failures.
% \item We propose SHAPE, a shift-aware preference alignment framework that adapts direct preference optimization to conditional diffusion forecasters. 
%and 
\item We propose SHAPE, a shift-aware preference alignment framework that mitigates the effects of location and scale shifts in diffusion-based PTSF by learning patch-wise preferences between ground-truth futures and shift-induced failure samples.
% We further extend it with patch-wise preference signals for fine-grained alignment under temporally localized shifts.
    % \item We develop a patch-wise preference formulation for fine-grained alignment under distribution shift, using local validity masks and non-stationarity weights to focus preference signals on shifted intervals instead of the entire prediction horizon.
    
    \item We conduct extensive experiments on benchmark time series datasets, showing that SHAPE improves probabilistic forecasting performance and robustness under distribution shift, particularly in high-shift regimes.
\end{itemize}

\section{Related Work}
% \vspace{1mm}
\noindent\textbf{Diffusion models for probabilistic time series forecasting.}
% Probabilistic time series forecasting (PTSF) aims to characterize the conditional distribution of future trajectories rather than producing a single point estimate. 
Diffusion-based PTSF models approximate the conditional predictive distribution by iteratively denoising future trajectories given historical observations. Early autoregressive methods, such as TimeGrad~\cite{DBLP:conf/icml/RasulSSV21}, generate future values sequentially, capturing temporal dependencies but suffering from slow sampling and potential error accumulation over long horizons. 
In contrast, non-autoregressive models denoise the prediction window in parallel and employ historical observations as denoising guidance~\cite{DBLP:conf/nips/TashiroSSE21,DBLP:conf/icml/ShenK23}. Some studies inject temporal structure via decomposition-based signals~\cite{DBLP:conf/iclr/FanW0HL024,DBLP:conf/iclr/YuanQ24, DBLP:conf/iclr/LiZYLZ025}, while others refine denoising with representation learning or auxiliary supervision~\cite{DBLP:conf/icdm/NaKK25,DBLP:conf/icdm/EskandariNasabHB25}.
Despite this progress, most methods still rely on a uniform denoising objective across training windows that does not explicitly account for distribution shift.
% , without explicitly addressing miscalibration in non-stationary regimes where uncertainty estimation is most critical.

\vspace{1mm}
\noindent\textbf{Time series forecasting under distribution shift.}
Distribution shift challenges time series forecasting because patterns learned from historical observations may not remain stable in future horizons. For deterministic forecasting,
mainstream methods such as RevIN~\cite{DBLP:conf/iclr/KimKTPCC22}, Non-stationary Transformer~\cite{DBLP:conf/nips/LiuWWL22}, and IB-TransDiff~\cite{DBLP:conf/icdm/NaKK25} use normalization or stationarization to factor out non-stationary statistical variations before learning temporal dependencies.
Other methods decompose non-stationary dynamics into predictable trend, seasonal, or spectral components~\cite{DBLP:conf/nips/WuXWL21,DBLP:conf/icml/ZhouMWW0022,DBLP:conf/icml/LiuWHL0BX25}. 
In probabilistic forecasting, diffusion-based methods address distribution shift by injecting non-stationary information into conditioning signals or endpoint distributions~\cite{DBLP:conf/icml/YeXG25,DBLP:conf/iclr/LiZYLZ025, li2024transformer}, adopting multi-granularity denoisers~\cite{DBLP:conf/iclr/FanW0HL024}, or performing post-hoc distribution calibration~\cite{DBLP:conf/nips/Lee0P24,DBLP:journals/corr/abs-2509-20928}. 
However, mitigating non-stationarity does not guarantee that the predictive distribution aligns with the true future regime.
% , as stationarized variants may appear plausible while deviating from realistic future dynamics. 
This motivates our preference-guided formulation, which explicitly favors ground-truth futures over location- and scale-shifted samples.

\vspace{1mm}
\noindent\textbf{Preference optimization for diffusion models.}
Preference optimization was originally developed for aligning language models with human preferences, with Direct Preference Optimization (DPO)~\cite{DBLP:conf/nips/RafailovSMMEF23} replacing explicit reward modeling with a pairwise classification objective. Diffusion-DPO~\cite{DBLP:conf/cvpr/WallaceDRZLPEXJ24} extends this idea to diffusion models by replacing the autoregressive log-likelihood ratio in DPO with a diffusion likelihood surrogate derived from the denoising evidence lower bound, thereby enabling pairwise preference optimization over generated samples. 
% However, directly applying this paradigm to probabilistic time series forecasting is non-trivial, since meaningful dispreferred futures must reflect plausible distribution shifts rather than trivial random perturbations. This calls for task-specific negative construction that captures realistic failure modes under distribution shift, rather than relying on trivial random perturbations.
While these methods demonstrate the effectiveness of pairwise preference optimization for generative models, its role in improving robustness to distribution shift in PTSF remains unexplored.
SHAPE addresses this gap by turning shift-induced forecasting failures into preference signals to post-train conditional diffusion forecasters.

\begin{figure*}[!tbp]
\centering
    \includegraphics[width=0.98\textwidth]{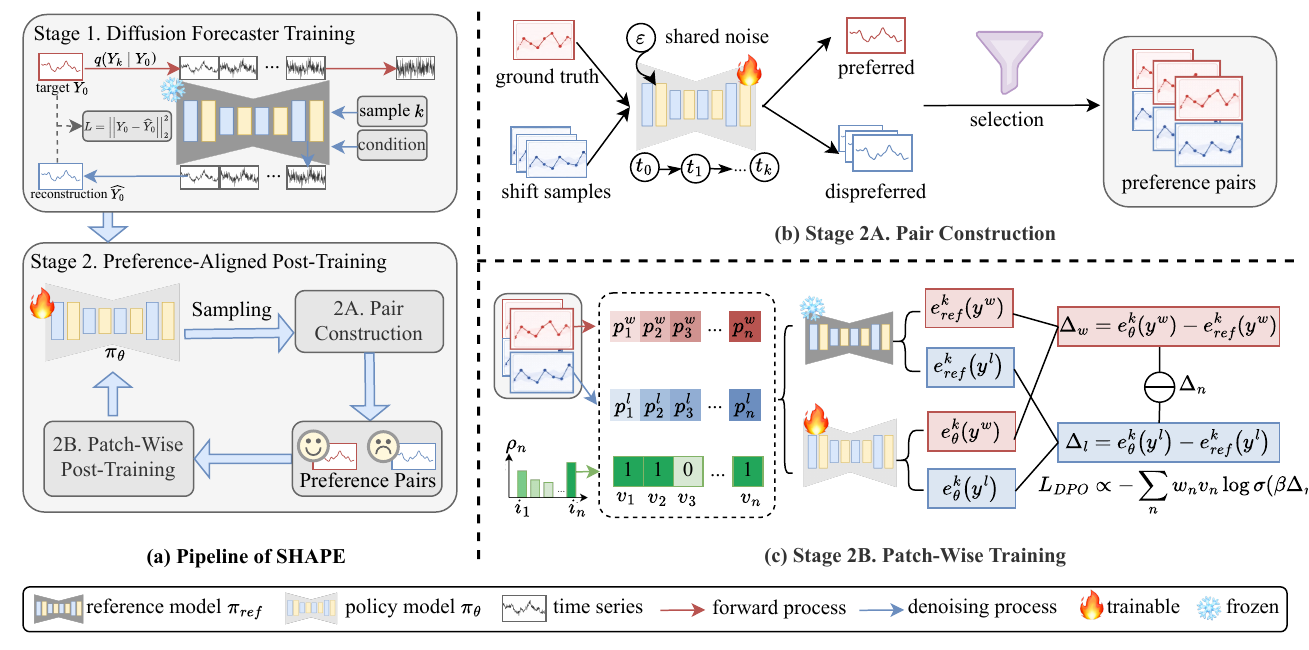}
\caption{
The Framework of SHAPE.
(a) SHAPE first trains a base diffusion forecaster and freezes it as $\pi_{\mathrm{ref}}$, then post-trains $\pi_\theta$ with shift-aware preferences.
(b) Preference pairs are constructed by projecting the observed future and structured shift samples through a shared-noise denoising trajectory and selecting valid preference pairs.
(c) Patch-wise Diffusion-DPO uses normalized weights $w_n$ derived from local non-stationarity scores $\rho_n$, together with validity masks $v_n$, to aggregate reference-anchored preference margins. The full weighted objective is given in Equation~(\ref{eq:total_loss}).
}
\label{fig:framework}
\vspace{-5mm}
\end{figure*}

\section{Preliminaries}
\label{preliminaries}

\subsection{Conditional Diffusion Models for Probabilistic Forecasting}
Given a historical multivariate observation $X_{1:L}\in\mathbb{R}^{L\times C}$, probabilistic time series forecasting (PTSF) aims to model the conditional distribution of the future sequence $Y_{1:H}\in\mathbb{R}^{H\times C}$:
\begin{equation}
p_\theta(Y_{1:H}\mid X_{1:L}),
\end{equation}
where $\theta$ denotes the learnable parameters, $L$, $H$, and $C$ denote the historical length, forecast horizon, and number of variables, respectively. For clarity, we hereafter omit the temporal subscripts when no ambiguity arises and use ${X}$ and ${Y}$ to denote ${X}_{1:L}$ and ${Y}_{1:H}$.

This conditional distribution can be parameterized by a conditional diffusion model~\cite{ho2020denoising}, which applies a fixed Gaussian noising process to $Y$ and learns a reverse denoising process conditioned on $X$.  Let $Y^{(0)}=Y$ denote the clean future sequence. The forward process is defined as:
\begin{equation}
Y^{(k)}
=
\sqrt{\bar{\alpha}_k}Y^{(0)}
+
\sqrt{1-\bar{\alpha}_k}\epsilon,
\qquad
\epsilon\sim\mathcal{N}(0,I),
\label{eq:forward_process}
\end{equation}
where \(Y^{(0)}\) denotes the clean future sequence, \(Y^{(k)}\) is its noisy version at diffusion step \(k\), and \(\bar{\alpha}_k\in(0,1)\) is a predefined cumulative noise coefficient. The reverse process reconstructs \(Y^{(0)}\) from noisy samples conditioned on $X$:
\begin{equation}
\label{eq:ddpm_reverse}
p_\theta(Y^{(k-1)}\mid Y^{(k)},X,k)
=
\mathcal{N}
\left(
Y^{(k-1)};
\mu_\theta(Y^{(k)},X,k),
\Sigma_k
\right),
\end{equation}
where $\mu_\theta$ is parameterized by the denoising network, and $\Sigma_k$ is a diffusion-step-dependent covariance.

Following the standard formulation, the conditional diffusion model is trained by
\begin{equation}
\label{eq:ddpm_loss}
\mathcal{L}_{\mathrm{diff}}(\theta)
=
\mathbb{E}_{(X,Y),k,\epsilon}
\left\|
Y^{(0)}-f_\theta(Y^{(k)},X,k)
\right\|_2^2,
\end{equation}
where $\epsilon\sim\mathcal{N}(0,I)$, $f_\theta$ denotes the denoising network, and $Y^{(k)}$ is obtained from Equation~(\ref{eq:forward_process}).
% In SHAPE, the Stage-1 conditional diffusion model is frozen and used as the reference model $\pi_{\mathrm{ref}}$.

\subsection{Direct Preference Optimization for Diffusion Models}
\label{sec_sub_dpo}
We denote the conditional forecasting distribution as a policy $\pi_\theta(Y\,|\,X)\equiv p_\theta(Y\,|\,X)$, and use $\pi_{\mathrm{ref}}$ as a fixed reference policy. Consider a preference dataset $\mathcal{D}_{p}=\{(X,Y^{w},Y^{l})\}$, where $Y^{w}$ is preferred over $Y^{l}$ given the same historical observation $X$. Under the Bradley-Terry model \cite{bradley1952rank},
\begin{equation}
p_{\mathrm{BT}}(Y^{w}\succ Y^{l}\,|\,X)
=
\sigma\left(r(X,Y^{w})-r(X,Y^{l})\right),
\end{equation}
where $r(X,Y)$ is a latent reward function. DPO avoids explicitly learning $r$ by using the optimal KL-regularized policy form:
\begin{equation}
r(X,Y)
=
\beta
\log
\frac{\pi_{\theta}(Y\,|\,X)}
     {\pi_{\mathrm{ref}}(Y\,|\,X)}
+
\beta\log Z(X),
\end{equation}
where $\pi_{\mathrm{ref}}$ is a fixed reference policy, $Z(X)$ is a $Y$-independent partition function that cancels in reward differences, and $\beta$ controls the reference constraint. This yields
\begin{equation}
\begin{aligned}
s_{\theta}(Y,X)
&=
\log
\frac{\pi_{\theta}(Y\mid X)}
{\pi_{\mathrm{ref}}(Y\mid X)}, \\
\mathcal{L}_{\mathrm{DPO}}(\theta)
&=
-\mathbb{E}_{X,Y^{w},Y^{l}}
\log\sigma\!\left(
\beta
\left[
s_{\theta}(Y^{w},X)-s_{\theta}(Y^{l},X)
\right]
\right).
\end{aligned}
\label{eq:dpo_loss}
\end{equation}

For diffusion models, the conditional likelihood $\pi_\theta(Y\,|\,X)$ 
is intractable because it requires marginalizing over the latent variables along the diffusion trajectory. Diffusion-DPO therefore replaces the policy log-ratio with an ELBO-derived denoising-error surrogate. Let $e_\theta(Y,X)$ denote the denoising error of model $\theta$ on noisy versions of $Y$ conditioned on $X$. Then,
\begin{equation}
\log
\frac{\pi_{\theta}(Y\,|\,X)}
     {\pi_{\mathrm{ref}}(Y\,|\,X)}
\approx
-e_{\theta}(Y,X)+e_{\mathrm{ref}}(Y,X).
\end{equation}

%michael: please adjust this formula, to fit to the column, ok
% done
Accordingly, the preference margin is defined as
\begin{equation}
\begin{aligned}
\Delta_{\mathrm{diff}}
=&\left[
e_{\theta}(Y^{l},X)-e_{\mathrm{ref}}(Y^{l},X)
\right] \\
&-\left[
e_{\theta}(Y^{w},X)-e_{\mathrm{ref}}(Y^{w},X)
\right].
\end{aligned}
\label{eq:diff_margin}
\end{equation}
The diffusion-DPO objective is then given by
\begin{equation}
\mathcal{L}_{\mathrm{DPO}}^{\mathrm{diff}}
=
-\mathbb{E}_{(X,Y^w,Y^l)\sim\mathcal{D}_p}
\log\sigma\left(\beta\Delta_{\mathrm{diff}}\right).
\label{equa:L_dpo}
\end{equation}

\section{Methodology}
Figure~\ref{fig:framework} illustrates the overall two-stage framework of SHAPE.
%In 
At 
Stage-1, we train a base conditional diffusion model and freeze it as the reference model $\pi_{\mathrm{ref}}$. Then, 
%in 
at 
Stage-2, the policy $\pi_\theta$ is initialized from $\pi_{\mathrm{ref}}$ and optimized with shift-aware preferences, while $\pi_{\mathrm{ref}}$ remains fixed to constrain policy drift during preference optimization.
SHAPE requires only a conditional diffusion model with a denoising objective and a sampling process, making the framework applicable to different conditional diffusion architectures. We describe Stage-2 in this section.

The design of Stage-2 is guided by three considerations: (i) Robust PTSF under distribution shift requires
learning not only from the ground-truth future but also from shift-induced forecasting failures, because positive signals alone may not prevent location bias and scale mismatch,
% modeling not only the ground truth future but also the 
%plausible yet incorrect modes
% shift-induced forecasts, because 
%existing supervised diffusion training provides %no explicit signal about which predictive modes should be discouraged.
% when only considering positive signals, the forecasting is prone to cause 
% relying only on positive signals may lead to location bias and scale mismatch, 
as illustrated in Figure \ref{fig:weather_intro_figure1}. 
% Standard supervised diffusion training provides positive reconstruction signals, but it does not explicitly specify which distributional modes should be avoided; this limitation becomes more pronounced when source-domain regularities no longer match the shifted predictive distribution.
(ii)  Preference pairs should be both shift-aware and trajectory-consistent. SHAPE therefore projects structured shift candidates through the diffusion denoising process and then compares the samples within each preference pair.
% observed future with plausible yet incorrect alternatives.
% preference pairs should informative and remain consistent with the diffusion denoising trajectory. Purely hand-crafted negatives can encode desired location or scale failures, but may fall outside the diffusion model's denoising trajectory, whereas randomly sampled negatives may expose arbitrary errors unrelated to distribution shift. SHAPE therefore project structured shift candidates to the diffusion mainfold and employ filtered selection to obtain losers that are shift-aware yet comparable to the winner.
(iii) Distribution shift can be temporally localized within the prediction horizon. SHAPE therefore performs patch-wise preference optimization with local validity masks and non-stationarity weights, providing fine-grained guidance where the shift is most pronounced.

\subsection{Shift-Aware Preference Formulation}
Following the above considerations, SHAPE formulates Stage-2 post-training as a shift-aware conditional preference problem.
For each training pair $(X,Y)$, we construct a ranked pair $(Y^w,Y^l)$ conditioned on the historical context $X$, denoted by $Y^w \succ Y^l\mid X$.
The preferred sample $Y^w$ %(denoted as ``winner" in Figure~\ref{fig:framework}) 
is derived from the ground-truth future $Y$, while the dispreferred sample $Y^l$ 
%(denoted as ``loser" in Figure~\ref{fig:framework}) 
is a shift-mismatched prediction conditioned on $X$. 
We interpret this pair as a ranking constraint on the conditional distribution: under the same historical context $X$, the updated policy should favor $Y^w$ over $Y^l$.
% This formulation turns distribution learning from purely positive reconstruction into relative supervision, encouraging the model to favor the observed non-stationary future over forecasts that reflect outdated or biased predictive patterns.

To learn this ranking constraint while preserving the denoising ability learned in Stage-1, SHAPE adopts a reference-anchored preference objective inspired by DPO~\cite{DBLP:conf/nips/RafailovSMMEF23}.
Specifically, we instantiate the Bradley-Terry preference model introduced in Section~\ref{preliminaries} with conditional diffusion trajectories: the Stage-2 model is treated as the policy $\pi_\theta(Y|X)$, and the frozen Stage-1 model serves as the reference policy $\pi_{\mathrm{ref}}(Y|X)$.
Following Diffusion-DPO~\cite{DBLP:conf/cvpr/WallaceDRZLPEXJ24}, we use 
Equation~(\ref{equa:L_dpo}) 
%(Section \ref{sec_sub_dpo}) 
as the base preference objective, which is further adapted for patch-wise, shift-weighted training in Section~\ref{Patch-wise Training Objective}.

\subsection{Shift-Aware Preference Pair Construction} \label{Online Negative Generation}
% (how sample)
Effective preference training depends critically on the quality of the constructed preference pairs~\cite{DBLP:conf/icml/ChowdhuryKN24,DBLP:journals/corr/abs-2508-18312}.
The key challenge is to construct preference pairs that are both shift-aware and trajectory-consistent: they should reflect 
%plausible forecasting failure modes 
systematic failure modes under distribution shift, while remaining comparable under the diffusion model's denoising process.
Shifted samples manually constructed from local statistics are shift-aware but may be off-trajectory, whereas randomly sampled model outputs are trajectory-consistent but often shift-agnostic.
To balance these requirements, SHAPE constructs 
%preference pairs 
% alternatives 
%michael: pls check "or loser candidates?"  ok
% loser candidates
dispreferred samples
in %three
two steps: shift candidate generation and diffusion-trajectory projection.
It then selects the resulting preference pairs.

\vspace{1mm}
\noindent\textbf{Shift candidate generation.}
%\subsubsection{Structured shift candidate generation.}
We focus on two common shift-induced failure modes in PTSF: (i) location mismatch, which biases the predictive center, and (ii) scale mismatch, which distorts predictive dispersion~\cite{DBLP:conf/icml/YeXG25}.

Let $X_{\mathrm{tail}}$ denote the most recent historical window, and let $(\mu_X,\sigma_X)$ and $(\mu_Y,\sigma_Y)$ be the temporal mean and standard deviation of $X_{\mathrm{tail}}$ and $Y$, computed independently for each variable.
The observed future serves as the preferred sample % \footnote{We follow DPO terminology to use winner and loser to represent preferred and dispreferred samples in this work, and will use both terms interchangeably hereafter.} 
in each pair before projection, denoted by $\tilde{Y}^w=Y$.
The dispreferred candidates are generated by under- or over-correcting the distributional change from $X_{\mathrm{tail}}$ to $Y$.

For each mismatch type $m\in\{\mathrm{loc}, \mathrm{scale}\}$, we use two dimensionless correction coefficients
$c_m \in \{c_m^-, c_m^+\}$, satisfying $0 \le c_m^- < 1 < c_m^+$.
The coefficient $c_m^- $ under-corrects the observed context-to-future distributional change, whereas $c_m^+$ over-corrects it.

For location mismatch, we shift the future center while preserving its temporal residual pattern:
\begin{equation}
\mathcal{T}_{\mathrm{loc}}^{c}(Y)
=
Y + (c-1)(\mu_Y-\mu_X),
\quad c \in \{c_{\mathrm{loc}}^-, c_{\mathrm{loc}}^+\}.
\end{equation}

For scale mismatch, let
\begin{equation}
r_\sigma = \frac{\sigma_Y+\varepsilon}{\sigma_X+\varepsilon}
\end{equation}
be the observed future-to-history scale ratio, where $\varepsilon>0$ is used for numerical stability.
We rescale deviations around the future mean as follows:
\begin{equation}
\mathcal{T}_{\mathrm{scale}}^c(Y)
= \mu_Y + r_\sigma^{c-1}(Y-\mu_Y), 
\quad c\in\{c_{\mathrm{scale}}^-,c_{\mathrm{scale}}^+\}.
\end{equation}

The resulting pre-projection dispreferred candidate set is defined as:
\begin{equation}
\tilde{\mathcal{Y}}^l
=
\{\mathcal{T}_{\mathrm{loc}}^c(Y)\}
\cup
\{\mathcal{T}_{\mathrm{scale}}^c(Y)\}.
\end{equation}
These candidates are tailored to the observed context-to-future discrepancies through $(\mu_X,\sigma_X,\mu_Y,\sigma_Y)$, while the dimensionless coefficients control the degree of under- and over-correction.
They represent shift-related failure directions and are further projected through the diffusion denoising process before being used as dispreferred samples.

% \textbf{Diffusion-Trajectory Projection.}
% To turn the analytic candidates into policy-realized trajectories, we apply a short-step SDEdit procedure to the pre-SDEdit winner candidate $\tilde{y}^{w}$ and each pre-SDEdit loser candidate $\tilde{y}^{l}\in\tilde{\mathcal{Y}}^{l}$. Let $k^\star$ denote the editing timestep. For a candidate $\tilde{y}$, we first diffuse it to $k^\star$ and then denoise it with the current policy $\pi_\theta$ conditioned on $x$:
% \begin{equation}
% \mathrm{Edit}_{\theta}(\tilde{y};x,t^\star,\epsilon)
% =
% \mathrm{Denoise}_{\theta}\left(q(\tilde{y}_{t^\star}\mid \tilde{y},\epsilon), x, t^\star\right).
% \end{equation}
% We use the same editing timestep and common random noise for all loser candidates, and apply the same editing budget to the winner candidate. This controls stochastic variation from the diffusion process, so the comparison mainly reflects the shift direction encoded by the candidates rather than independent sampling noise. The realized winner and loser candidates are
% \begin{equation}
% \begin{aligned}
% y^{w} &= \mathrm{Edit}_{\theta}(\tilde{y}^{w};x,t^\star,\epsilon), \\
% \mathcal{Y}^{l} &= \{\mathrm{Edit}_{\theta}(\tilde{y}^{l};x,t^\star,\epsilon)\mid \tilde{y}^{l}\in\tilde{\mathcal{Y}}^{l}\}.
% \end{aligned}
% \end{equation}
\vspace{1mm}
\noindent\textbf{Diffusion-trajectory projection.}
To make the structured candidates comparable within the diffusion model's denoising process, we project them through a short diffusion trajectory. Inspired by SDEdit \cite{mengsdedit}, the projection first diffuses each candidate to an intermediate timestep and then denoises it with the current policy.

Let $k^\star$ denote the projection timestep.
For a pre-projection candidate $\tilde{Y}$, we first diffuse it to $k^\star$ with noise $\epsilon$, and then denoise it with the current policy $\pi_\theta$ conditioned on $X$:
\begin{equation}
\Pi_\theta(\tilde{Y}; X, k^\star, \epsilon)
=
\mathrm{Denoise}_\theta
\left(
\sqrt{\bar{\alpha}_{k^\star}}\tilde{Y}
+
\sqrt{1-\bar{\alpha}_{k^\star}}\epsilon,
X,k^\star
\right).
\end{equation}
We use the same projection timestep and the same random noise for all candidates in the pair construction process.
This reduces stochastic variation from diffusion sampling, so that the comparison mainly reflects the structured shift direction rather than independent sampling noise.
The projected candidates are:
\begin{equation}
Y^w = \Pi_\theta(\tilde{Y}^w; X, k^\star, \epsilon), 
\mathcal{Y}^l =
\left\{
\Pi_\theta(\tilde{Y}^l; X, k^\star, \epsilon)
\,\middle|\,
\tilde{Y}^l \in \tilde{\mathcal{Y}}^l
\right\}.
\end{equation}

\vspace{1mm}
\noindent\textbf{Preference pair selection.}
After projection, not every candidate in $\mathcal{Y}^l$ yields a useful preference signal: some candidates may be corrected by the denoising process, while others may become trivially worse.
We therefore apply a lightweight horizon-level filter to select a hard but valid dispreferred sample.
We measure the discrepancy of a candidate $\hat{Y}$ from the observed future $Y$ using mean absolute error:
\begin{equation}
d(\hat{Y},Y)
=
\frac{1}{HC}
\sum_{t=1}^{H}
\sum_{j=1}^{C}
|\hat{Y}_{t,j}-Y_{t,j}|,
\end{equation}
where $H$ is the forecast horizon and $C$ is the number of variables.
For each projected dispreferred candidate $\hat{Y}\in\mathcal{Y}^l$, we define its degradation relative to the projected preferred candidate $Y^w$ as:
\begin{equation}
\Delta(\hat{Y})
=
d(\hat{Y},Y)-d(Y^w,Y).
\end{equation}
The valid dispreferred pool and the final dispreferred sample are then given by:
\begin{equation}
\mathcal{C}^l
=
\{\hat{Y}\in\mathcal{Y}^l \mid \Delta(\hat{Y})>0\},
\qquad
Y^l
=
\arg\min_{\hat{Y}\in\mathcal{C}^l}
\Delta(\hat{Y}).
\end{equation}
If $\mathcal{C}^l$ is empty, the sample is skipped for the preference term.
This min-hard selection keeps the dispreferred sample worse than the preferred one while avoiding overly easy alternatives.
% Although the subsequent objective is patch-wise, we select a single rejected trajectory at the horizon level.
% Selecting different rejected candidates for different patches would introduce boundary artifacts and break the diffusion-trajectory consistency established by the projection step.

\subsection{Shift-Weighted Patch-wise Training Objective} \label{Patch-wise Training Objective}
% (how optimize)
% Section~\ref{Online Negative Generation} constructs a full-horizon preference pair $(Y^w,Y^l)$ by selecting a loser that is worse than the winner at the sequence level. However, distributional mismatch in PTSF is often temporally heterogeneous, so the sequence-level preference may not hold on every local interval. A loser can be worse overall while being comparable to, or even better than, the winner on some patches. Applying one sequence-level label to the entire horizon would dilute localized shift errors and may introduce false preference supervision on well-aligned intervals. SHAPE therefore evaluates the DPO objective patch-wise: each patch contributes only when the loser is locally worse than the winner, and the contribution is further weighted by a non-stationarity score.
Given a preference pair $(Y^w, Y^l)$ constructed above, a straightforward DPO objective would assign the same preference label to the entire prediction window.
However, the distribution shift in PTSF is often temporally heterogeneous: a dispreferred sample that is worse over the whole horizon may still match the observed future on some local intervals.
% , making those intervals unreliable for preference supervision.
Applying a sequence-level preference uniformly to all time steps can obscure localized shift errors and introduce spurious supervision for patches where no reliable preference signal exists.
SHAPE therefore optimizes preferences at the patch level, where each patch is weighted by its shift level and masked out when the constructed pair does not provide a valid preference signal.

\vspace{1mm}
\noindent\textbf{Patch-wise shift weighting.}
We divide the prediction horizon of length $H$ into $N$ non-overlapping contiguous patches $\{I_n\}_{n=1}^{N}$, where each patch contains $H/N$ time steps.
For each patch, we measure local non-stationarity by comparing the location and scale of the observed future with those of the recent historical window $X_{\mathrm{tail}}$:
\begin{equation}
\rho_n =
\frac{1}{C}\sum_{c=1}^{C}
\left(
\frac{|\mu_{Y,n,c}-\mu_{X,c}|}{\sigma_{X,c}+\varepsilon}
+
\left|
\log \frac{\sigma_{Y,n,c}+\varepsilon}{\sigma_{X,c}+\varepsilon}
\right|
\right),
\end{equation}
where $\mu_{Y,n,c}$ and $\sigma_{Y,n,c}$ are the mean and standard deviation of the $n$-th future patch for variable $c$, and $\mu_{X,c}$ and $\sigma_{X,c}$ are computed from $X_{\mathrm{tail}}$.
We normalize the scores within each sample to obtain patch weights:
\begin{equation}
w_n =
\frac{\rho_n}{\frac{1}{N}\sum_{j=1}^{N}\rho_j+\varepsilon}.
\end{equation}
The normalized weight $w_n$ emphasizes patches whose future statistics deviate more strongly from the recent historical state.

\vspace{1mm}
\noindent\textbf{Patch-wise training objective.}
Given a preference pair $(Y^w,Y^l)$, we instantiate the Diffusion-DPO surrogate introduced in the preliminary section at the patch level.
Let $(Y^w)^{(k)}$ and $(Y^l)^{(k)}$ be the noisy versions of $Y^w$ and $Y^l$ generated with the same noise realization.
For patch $I_n$, the local denoising error of model $\pi$ is defined as:
\begin{equation}
e_\pi^n(Y)
=
\frac{1}{|I_n|C}
\sum_{i\in I_n}\sum_{c=1}^{C}
\left\|
f_\pi(Y^{(k)},X,k)_{i,c}-Y_{i,c}
\right\|_2^2 ,
\end{equation}
where $f_\pi$ denotes the denoising network of either the trainable policy $\pi_\theta$ or the frozen reference $\pi_{\mathrm{ref}}$.
The patch-wise preference margin is:
\begin{equation}
\Delta_n
=
\left[e_\theta^n(Y^l)-e_{\mathrm{ref}}^n(Y^l)\right]
-
\left[e_\theta^n(Y^w)-e_{\mathrm{ref}}^n(Y^w)\right].
\end{equation}
A larger $\Delta_n$ indicates that, relative to the frozen reference, the trainable policy improves the denoising fit of the preferred sample over the dispreferred one on patch $I_n$.

We aggregate the patch-wise margins into a single preference loss by weighting each valid patch according to its local shift score $w_n$:
\begin{equation}
\label{eq:total_loss}
\mathcal{L}_{\mathrm{DPO}}
=
-
\frac{1}{\sum_{n=1}^{N} w_n v_n+\varepsilon}
\sum_{n=1}^{N}
w_n v_n \log \sigma(\beta\Delta_n),
\end{equation}
where $\beta$ is the DPO temperature and $v_n\in\{0,1\}$ indicates whether patch $n$ provides a valid local preference signal, calculated by comparing the patch-wise MAE of the
dispreferred and preferred samples to the observed future. Specifically, $v_n=1$ if $d_n(Y^l,Y)>d_n(Y^w,Y)$, and $v_n=0$ otherwise,
where $d_n$ is the patch-wise version of Equation~(17) computed only over $I_n$.
If no valid patch exists for a sample, the pair is skipped for the preference loss computation.

The final Stage-2 objective combines the standard diffusion reconstruction loss with the shift-weighted preference loss:
\begin{equation}
\mathcal{L}_{\mathrm{stage2}}
=
\mathcal{L}_{\mathrm{diff}}
+
\lambda_{\mathrm{DPO}}\mathcal{L}_{\mathrm{DPO}},
\end{equation}
%with 
where 
$\lambda_{\mathrm{DPO}}$ is empirically selected to balance the two losses (Section \ref{sec:sub_hp}). The reconstruction term preserves the base denoising capability, while the preference term corrects localized distributional failures only on valid, shift-weighted patches. All preference-pair construction steps are performed only during Stage-2 training.
At test time, SHAPE does not perform candidate generation, SDEdit projection, or pair selection. Instead, it samples from the updated policy $\pi_\theta$ with the same conditional diffusion sampler as the base model.

\section{Experiments} 
\label{Experiments}

\subsection{Experimental Settings}

\begin{table}[!tbp]
\centering
\caption{Dataset statistics and distribution shift levels.}
\label{tab:dataset}
\renewcommand{\arraystretch}{1.15}
\begin{tabular}{lccccc}
\toprule
\textbf{Dataset} & \textbf{Dim.} & \textbf{Steps} & \textbf{Freq.} & \textbf{Avg. NSI} & \textbf{NS Level} \\
\midrule
EXG     & 8   & 7,588  & 1 day  & 1.470 & \multirow{4}{*}{High} \\
Weather & 21  & 52,696 & 10 min & 1.304 &  \\
ETTh2   & 7   & 17,420 & 1 hour & 0.725 &  \\
ETTm2   & 7   & 60,680 & 15 min & 0.660 &  \\
\midrule
ETTm1   & 7   & 69,680 & 15 min & 0.635 & \multirow{3}{*}{Moderate} \\
Solar   & 137 & 52,560 & 10 min & 0.589 &  \\
ETTh1   & 7   & 17,420 & 1 hour & 0.550 &  \\
\midrule
ECL     & 321 & 26,304 & 1 hour & 0.273 & \multirow{2}{*}{Low} \\
Traffic & 862 & 17,544 & 1 hour & 0.265 &  \\
\bottomrule
\end{tabular}
\begin{minipage}{0.88\columnwidth}
\footnotesize
\vspace{1.5mm}
\textit{Note:} Dim., Steps, and Freq. denote the number of variables, time steps, and sampling frequency, respectively. NSI denotes the non-stationarity index; NS Level denotes the non-stationarity level.
\end{minipage}
\vspace{-5mm}
\end{table}

\noindent\textbf{Datasets.}
We conduct experiments on nine multivariate forecasting datasets from diverse real-world domains: ETTh1, ETTh2, ETTm1, ETTm2, EXG, Weather, Solar, Traffic, and ECL. The ETT datasets~\cite{haoyietal-informer-2021} contain electricity transformer measurements at hourly or 15-minute frequencies. The Weather\footnote{\url{https://www.bgc-jena.mpg.de/wetter/}} and Solar~\cite{DBLP:conf/sigir/LaiCYL18} datasets involve meteorological and photovoltaic generation dynamics. Traffic\footnote{\url{https://pems.dot.ca.gov/}} and ECL\footnote{\url{https://archive.ics.uci.edu/ml/datasets/ElectricityLoadDiagrams20112014}} capture road occupancy and electricity consumption at large scale. EXG~\cite{DBLP:conf/sigir/LaiCYL18} contains multivariate exchange-rate series with strong distributional variation. All datasets are split chronologically following standard forecasting protocols: a 12/4/4-month split for the ETT datasets and a 7:1:2 split for the remaining datasets.
% These datasets provide a broad testbed with different temporal resolutions, variable dimensions, and degrees of non-stationarity. Following common forecasting protocols, each dataset is split chronologically into training, validation, and test subsets. Unless otherwise specified, all methods use the same input-output setting and are evaluated on multivariate probabilistic forecasts over the test horizon.

\begin{table*}[!tbp]
\centering
\caption{CRPS comparison on different datasets. Lower values indicate better performance.}
\renewcommand{\arraystretch}{1.10}
\setlength{\tabcolsep}{5.0pt}
\begin{tabular}{lcccccccc}
\toprule
\textbf{Dataset}
& \textbf{TMDM}~\cite{li2024transformer}
& \textbf{Diffusion-TS}~\cite{DBLP:conf/iclr/YuanQ24}
& \textbf{NsDiff}~\cite{DBLP:conf/icml/YeXG25}
& \textbf{CW-Diff}~\cite{DBLP:journals/corr/abs-2509-20928}
& \textbf{CCDM}~\cite{li2026ccdm}
& \textbf{MMPD}~\cite{zhangmmpd}
& \textbf{D$^3$U}~\cite{DBLP:conf/iclr/LiZYLZ025}
& \textbf{SHAPE (ours)} \\
\midrule
EXG
& \crps{0.3210}{0.0016}
& \crps{1.2189}{0.0082}
& \crps{0.2438}{0.0130}
& \crps{0.2504}{0.0088}
& \crps{0.2554}{0.0051}
& \second{0.2250}{0.0008}
& \crps{0.2316}{0.0057}
& \best{0.2239}{0.0020} \\

Weather
& \crps{0.2365}{0.0074}
& \crps{0.3953}{0.0393}
& \crps{0.2486}{0.0031}
& \crps{0.7063}{0.0181}
& \second{0.1978}{0.0003}
& \crps{0.2152}{0.0030}
& \crps{0.1981}{0.0062}
& \best{0.1882}{0.0001} \\

ETTh2
& \crps{0.4632}{0.0440}
& \crps{1.0993}{0.0477}
& \crps{0.4471}{0.0321}
& \crps{0.3940}{0.0263}
& \second{0.3246}{0.0002}
& \crps{0.3251}{0.0187}
& \crps{0.3315}{0.0121}
& \best{0.3104}{0.0003} \\

ETTm2
& \crps{0.3549}{0.0059}
& \crps{1.0467}{0.1078}
& \crps{0.2593}{0.0078}
& \crps{0.2722}{0.0190}
& \best{0.2257}{0.0005}
& \crps{0.2352}{0.0009}
& \crps{0.2313}{0.0016}
& \second{0.2268}{0.0002} \\

ETTm1
& \crps{0.3634}{0.0104}
& \crps{0.5642}{0.0223}
& \crps{0.3972}{0.0170}
& \crps{0.3780}{0.0111}
& \second{0.2788}{0.0007}
& \crps{0.2825}{0.0002}
& \crps{0.2826}{0.0015}
& \best{0.2770}{0.0001} \\

Solar
& \crps{0.3698}{0.0024}
& \crps{0.4663}{0.1073}
& \crps{0.2228}{0.0034}
& \crps{1.1505}{0.1124}
& \crps{0.2531}{0.0003}
& \crps{0.1803}{0.0008}
& \second{0.1780}{0.0014}
& \best{0.1745}{0.0003} \\

ETTh1
& \crps{0.4759}{0.0080}
& \crps{0.6133}{0.0096}
& \crps{0.3923}{0.0103}
& \crps{0.3978}{0.0098}
& \second{0.3211}{0.0003}
& \best{0.3199}{0.0015}
& \crps{0.3394}{0.0067}
& \second{0.3211}{0.0003} \\

ECL
& \crps{0.4441}{0.0006}
& \crps{0.6044}{0.0232}
& \crps{0.2822}{0.0017}
& \crps{0.6120}{0.0958}
& \second{0.1893}{0.0003}
& \crps{0.1950}{0.0002}
& \crps{0.1915}{0.0017}
& \best{0.1886}{0.0000} \\

Traffic
& \crps{0.5743}{0.0149}
& \crps{0.6298}{0.0056}
& \crps{0.3578}{0.0008}
& \crps{0.6526}{0.0106}
& \crps{0.3077}{0.0002}
& \crps{0.2284}{0.0002}
& \second{0.2075}{0.0008}
& \best{0.2053}{0.0001} \\
\bottomrule
\end{tabular}

\vspace{1.0mm}
\begin{minipage}{0.90\textwidth}
\footnotesize
\raggedright
\textit{Note:} Results are reported as mean $\pm$ standard deviation. Bold indicates the best result, and underline indicates the second-best result.
\end{minipage}
\label{tab:crps_results}
\end{table*}

\begin{table}[!tbp]
\centering
\caption{Auxiliary results on high-NSI datasets.}
\renewcommand{\arraystretch}{1.08}
\setlength{\tabcolsep}{2.2pt}
\begin{tabular}{llcccc}
\toprule
\textbf{Metric} & \textbf{Dataset}
& \textbf{TMDM}~\cite{li2024transformer}
& \textbf{NsDiff}~\cite{DBLP:conf/icml/YeXG25}
& \textbf{D$^3$U}~\cite{DBLP:conf/iclr/LiZYLZ025}
& \textbf{SHAPE} \\
\midrule
\multirow{4}{*}{\shortstack[c]{QICE\\($\downarrow$)}}
& EXG
& \auxres{0.0436}{0.0005}
& \auxres{0.0408}{0.0049}
& \second{0.0383}{0.0075}
& \best{0.0356}{0.0014} \\

& Weather
& \second{0.0361}{0.0008}
& \auxres{0.0425}{0.0032}
& \auxres{0.0367}{0.0088}
& \best{0.0265}{0.0001} \\

& ETTh2
& \auxres{0.0496}{0.0063}
& \auxres{0.0456}{0.0035}
& \best{0.0440}{0.0081}
& \second{0.0449}{0.0003} \\

& ETTm2
& \auxres{0.0358}{0.0008}
& \auxres{0.0342}{0.0033}
& \second{0.0317}{0.0015}
& \best{0.0312}{0.0000} \\

\midrule
\multirow{4}{*}{\shortstack[c]{MSE\\($\downarrow$)}}
& EXG
& \auxres{0.2791}{0.0103}
& \auxres{0.2058}{0.0238}
& \second{0.1862}{0.0027}
& \best{0.1787}{0.0031} \\

& Weather
& \auxres{0.2828}{0.0146}
& \auxres{0.2681}{0.0065}
& \second{0.2120}{0.0042}
& \best{0.2050}{0.0001} \\

& ETTh2
& \auxres{0.7697}{0.1397}
& \auxres{0.7251}{0.0923}
& \second{0.4329}{0.0361}
& \best{0.3847}{0.0006} \\

& ETTm2
& \auxres{0.5655}{0.0280}
& \auxres{0.2419}{0.0175}
& \second{0.2389}{0.0008}
& \best{0.2340}{0.0004} \\
\bottomrule
\end{tabular}
\label{tab:aux_main}
\end{table}

To analyze robustness under distribution shift, we compute a window-level non-stationarity index (NSI) for each sample. Given the $i$-th historical observation $X_i$ and its future target $Y_i$, NSI measures the location-scale discrepancy between the recent history and the prediction window:
\begin{equation}
\rho_i = \frac{1}{C}\sum_{c=1}^{C}
\left(
\frac{|\mu_{Y_i,c}-\mu_{X_i,c}|}{\sigma_{X_i,c}+\varepsilon}
+
\left|
\log \frac{\sigma_{Y_i,c}+\varepsilon}{\sigma_{X_i,c}+\varepsilon}
\right|
\right),
\label{eqa:nsi}
\end{equation}
where $\mu$ and $\sigma$ denote the temporal mean and standard deviation, respectively, and $\varepsilon>0$ ensures numerical stability. This score captures local changes in location and scale from the conditioning context to the future horizon within each forecasting window.
The dataset-level NSI reported in Table~\ref{tab:dataset} is obtained by averaging $\rho_i$ over all test windows of each dataset. We then group datasets into high-, moderate-, and low-NSI regimes according to their relative NSI ranking.
% For group-wise analysis, we calibrate thresholds on the training-window NSI distribution and assign test windows to in-domain, mild-shift, or severe-shift groups according to their $\rho_i$ values.

% Table~\ref{tab:dataset} reports the dataset statistics, average NSI, and the proportions of in-domain, mild-shift, and severe-shift windows. Main performance comparisons are conducted on all datasets, while detailed robustness and diagnostic analyses focus on the datasets with the strongest non-stationarity.

% For group-wise robustness analysis, we calibrate the NSI thresholds on the training split of each dataset. Let $\tau_{\mathrm{mild}}$ and $\tau_{\mathrm{severe}}$ be the 70th and 90th percentiles of training-window NSI values. Each test window is assigned to one of three regimes:
% in-domain if $\rho_i \leq \tau_{\mathrm{mild}}$, mild-shift if $\tau_{\mathrm{mild}} < \rho_i \leq \tau_{\mathrm{severe}}$, and severe-shift if $\rho_i > \tau_{\mathrm{severe}}$. These labels are used for stratified evaluation and reveal how forecasting performance changes as the future distribution deviates from the recent history.

\vspace{1mm}
\noindent\textbf{Baselines.}
We compare SHAPE with recent diffusion-based probabilistic forecasting methods from three families.

\begin{itemize}
    \item \textit{Conditional diffusion forecasters.}
    TMDM~\cite{li2024transformer} modulates the diffusion forward and reverse processes using Transformer-based historical representations for multivariate probabilistic forecasting. Diffusion-TS~\cite{DBLP:conf/iclr/YuanQ24} provides an interpretable diffusion framework for general time-series generation and forecasting.

    \item \textit{Patch-based diffusion forecasters.}
    D$^3$U~\cite{DBLP:conf/iclr/LiZYLZ025} decouples deterministic prediction and uncertainty modeling by combining a point forecasting model with a PatchDN conditional diffusion model. MMPD~\cite{zhangmmpd} introduces a multi-mode patch diffusion loss to generate diverse future trajectories with associated probabilities.

    \item \textit{Non-stationary diffusion forecasters.}
    NsDiff~\cite{DBLP:conf/icml/YeXG25} uses a location-scale noise model with conditional mean and variance estimators and an uncertainty-aware noise schedule. CW-Diff~\cite{DBLP:journals/corr/abs-2509-20928} performs conditionally whitened generation using conditional means and sliding-window covariance estimates. CCDM~\cite{li2026ccdm} combines conditional diffusion with channel-aware contrastive learning and strengthens the predictive information shared between historical observations and future trajectories.
\end{itemize}

% We also report the Stage-1 reference forecaster and a continued Stage-2 training variant without preference alignment, which isolate the effect of SHAPE from the underlying diffusion backbone and from additional training.

\vspace{1mm}
\noindent\textbf{Evaluation metrics.}
We evaluate probabilistic forecasting from three complementary perspectives. 
For probabilistic accuracy, we use the continuous ranked probability score (CRPS)~\cite{matheson1976scoring} as the primary measure. Given $M$ generated samples $\{\hat{Y}^{(m)}\}_{m=1}^{M}$ for target $Y$, CRPS is computed as:
\begin{equation}
\mathrm{CRPS}
=
\frac{1}{M}\sum_{m=1}^{M}|\hat{Y}^{(m)}-Y|
-
\frac{1}{2M^2}\sum_{m=1}^{M}\sum_{n=1}^{M}
|\hat{Y}^{(m)}-\hat{Y}^{(n)}|.
\end{equation}

For calibration, we report 
%michael: ? what is QICE? done ok
Quantile Interval Coverage Error (QICE)~\cite{han2022card} to measure the average deviation between empirical and nominal quantile coverage:
\begin{equation}
\mathrm{QICE}
=
\frac{1}{B}\sum_{b=1}^{B}
\left|
\hat{p}_b-\frac{1}{B}
\right|,
\end{equation}
where $B$ is the number of quantile bins and $\hat{p}_b$ is the empirical fraction of observations falling into the $b$-th predictive quantile interval. We additionally report MSE computed from the predictive mean to verify that SHAPE does not trade off point prediction accuracy against probabilistic alignment. Lower CRPS, QICE, and MSE indicate better performance.

\vspace{1mm}
\noindent\textbf{Implementation details.}
Unless otherwise specified, experiments use an input length of $T_{\mathrm{in}}=96$ and a prediction length of $H=192$. SHAPE uses D$^3$U as the backbone (Stage-1) in the main experiments. The diffusion model is trained with 100 diffusion steps. During inference, we use DPM-Solver \cite{DBLP:conf/nips/0011ZB0L022} with 20 sampling steps and generate 100 forecast samples per input window. All baseline methods are rerun from their official implementations under the same data splits and evaluation protocol. Results are reported as mean $\pm$ standard deviation over three random seeds $\{2021, 2024, 2027\}$. For Stage-2 alignment, we use $\beta=5$, $\lambda_{\mathrm{DPO}}=0.1$, a $1\times10^{-6}$ learning rate, $4$ loss patches, and $5$ alignment epochs. The batch size is 128 for large datasets and 64 for smaller datasets. All experiments are conducted on a single NVIDIA RTX 5090 GPU with 32 GB of memory. 
% For reproducibility, an anonymized repository is provided at: \url{https://anonymous.4open.science/r/shape-anonymous-review-83C1/}.

%\subsection{Main results.}
\subsection{Main Results}

Table~\ref{tab:crps_results} reports the main CRPS comparison. SHAPE achieves the best result on seven out of nine datasets and ranks second on the remaining two, with an average CRPS reduction of 1.4\% relative to the strongest baseline on each dataset. The gains are particularly visible on high-NSI datasets such as Weather and ETTh2, where SHAPE improves CRPS by 4.9\% and 4.4\%, respectively. 
On ETTm2 and ETTh1, SHAPE is slightly behind CCDM~\cite{li2026ccdm} and MMPD~\cite{zhangmmpd}.
%, respectively. 
The smaller gains may reflect shape distortions or cross-channel shifts beyond the location and scale mismatches targeted by SHAPE, which MMPD's multi-mode diffusion and CCDM's channel-aware modeling may better capture. Still, SHAPE ranks second on both datasets, indicating that preference alignment complements backbone-specific designs.

Table~\ref{tab:aux_main} further shows that CRPS gains do not come from sacrificing calibration or point prediction accuracy: on the four high-NSI datasets, SHAPE reduces the average QICE by approximately 7.9\% and the average MSE by approximately 6.3\% compared with the strongest representative baseline in each metric.

% Table~\ref{tab:crps_results} reports the CRPS comparison across all datasets. SHAPE achieves the best CRPS on seven out of nine datasets and the second-best result on the remaining two datasets. The improvement is especially consistent on datasets with stronger distribution shift: among the four high-NSI datasets in Table~\ref{tab:dataset}, SHAPE ranks first on EXG, Weather, and ETTh2, and second on ETTm2. Compared with recent diffusion-based forecasters, SHAPE provides consistent gains across conditional diffusion, patch-based diffusion, and non-stationary diffusion baselines, showing that shift-aware preference alignment improves probabilistic forecasting beyond architectural modifications alone. SHAPE also exhibits small standard deviations across seeds, indicating stable performance.

% Table~\ref{tab:aux_main} further examines whether the CRPS improvement comes at the expense of calibration or point forecasting accuracy. We report QICE and MSE on the four high-NSI datasets using representative strong methods from the baseline families. SHAPE obtains the best QICE on three of the four datasets and remains second-best on ETTh2. For MSE, SHAPE achieves the best result on EXG, Weather, and ETTh2, and remains competitive on ETTm2. These results suggest that SHAPE's probabilistic gains are not accompanied by systematic degradation in calibration or deterministic forecasting accuracy.
% This supports the role of preference alignment as a complementary mechanism to existing architectural designs.

\subsection{Shift Robustness Analysis} \label{shift_analysis}
\begin{figure}[!tbp]
\centering
\subfloat[]{
    % \includegraphics[width=0.90\columnwidth]{figures/exg_ns_group_sota_crps_outline.pdf}
    % \label{fig:crps_trend}
    \includegraphics[width=0.48\columnwidth]{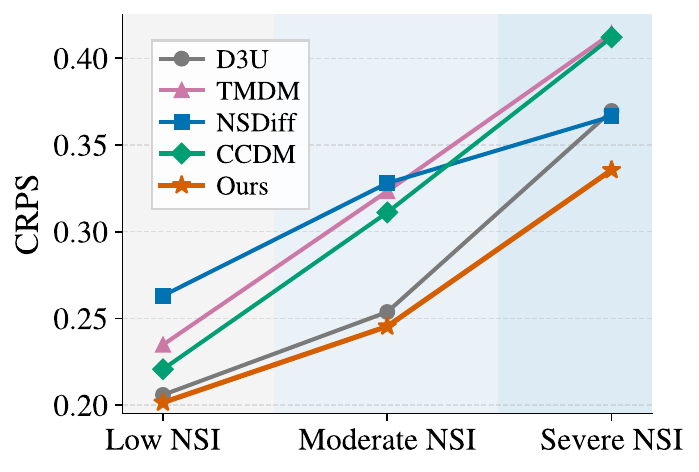}
    \label{fig:crps_trend}
}
%\vspace{0.02mm}
\subfloat[]{
    % \includegraphics[width=0.95\columnwidth]{figures/ns_group_crps_improvement_heatmap.pdf}
    % \label{fig:crps_heatmap}
    \includegraphics[width=0.48\columnwidth]{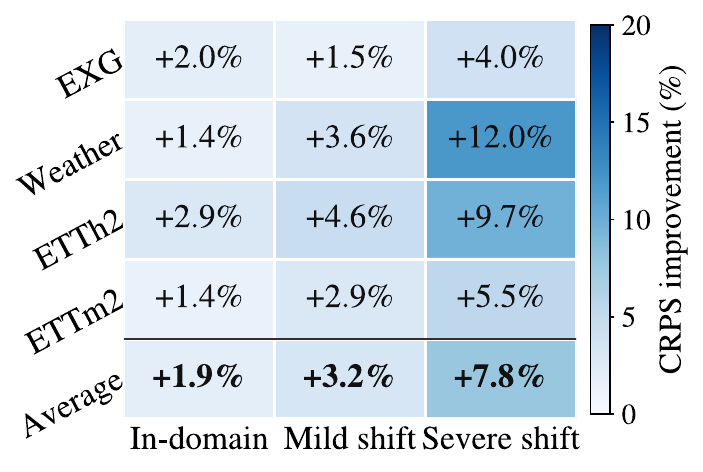}
    \label{fig:crps_heatmap}
}
\caption{Performance analysis under different distribution shift levels: (a) CRPS trends across shift levels; (b) CRPS improvement heatmap.}
\label{fig:shift_analysis}
\vspace{-3mm}
\end{figure}

To verify the effectiveness of SHAPE under distribution shift, we analyze whether its gains become larger as the shift level increases. We first compare performance across shift levels and measure the relative gain over a Stage-2 variant trained without preference alignment in Figure~\ref{fig:shift_analysis}, and then evaluate whether such gains persist across prediction horizons.

In Figure~\ref{fig:crps_trend}, SHAPE consistently achieves the lowest CRPS in all three NSI groups, and its advantage over the strongest competing baseline remains evident in the severe-shift regime. 
% compares SHAPE with representative baselines on EXG after stratifying test windows into in-domain, mild-shift, and severe-shift groups. All methods degrade as the shift level increases, confirming that the NSI grouping captures increasingly challenging forecasting regimes. SHAPE achieves the lowest CRPS in all three groups. The advantage is modest in the in-domain and mild-shift groups, where D$^3$U is also competitive, but becomes more pronounced under severe shift. In contrast, TMDM and CCDM show a sharper increase in CRPS as the regime moves from mild to severe shift. These results indicate that SHAPE improves robustness not only on average, but also on the most shifted forecasting windows.
Figure~\ref{fig:crps_heatmap} further isolates the effect of preference alignment by comparing SHAPE with a Stage-2 variant trained without preference alignment under the same post-training setup. SHAPE improves CRPS in every dataset-regime cell, with the average gain increasing from 1.9\% on in-domain windows to 3.2\% on mild-shift windows and 7.8\% on severe-shift windows. This pattern supports the central design of SHAPE: preference alignment is more useful under stronger distribution shift.

Table~\ref{tab:horizon_results} complements the shift-level analysis by evaluating SHAPE across four prediction horizons $\{96,192,336,720\}$ on Weather. Applying SHAPE to D$^3$U consistently lowers CRPS at all reported horizons, with relative gains ranging from 4.9\% to 12.2\%. This suggests that shift-aware alignment improves robustness across both NSI regimes and prediction horizons.

\begin{table}[!t]
\centering
\caption{CRPS comparison on Weather across prediction horizons $\{96,192,336,720\}$. Gain reports the relative CRPS reduction.}
\renewcommand{\arraystretch}{1.08}
\setlength{\tabcolsep}{4.2pt}
\begin{tabular}{lcccc}
\toprule
\textbf{Method} & \textbf{96} & \textbf{192} & \textbf{336} & \textbf{720} \\
\midrule
D$^3$U
& \auxres{0.1775}{0.0020}
& \auxres{0.1981}{0.0062}
& \auxres{0.2362}{0.0062}
& \auxres{0.2822}{0.0054} \\

+SHAPE
& \auxres{0.1558}{0.0002}
& \auxres{0.1882}{0.0001}
& \auxres{0.2244}{0.0013}
& \auxres{0.2589}{0.0003} \\

\midrule
Gain
& $12.2\%$
& $5.0\%$
& $4.9\%$
& $8.3\%$ \\
\bottomrule
\label{tab:horizon_results}
\end{tabular}
\vspace{-9mm}
\end{table}

\subsection{Alignment Objective and Pair Construction}
We next examine two design questions behind SHAPE: 
% (i) why reference-aware preference alignment is preferable to continued diffusion training, direct contrastive alignment, or CRPS-only fine-tuning under distribution shift; 
(i) whether reference-aware preference alignment is a suitable Stage-2 objective for PTSF under distribution shift; and 
(ii) whether the constructed preference pairs provide useful supervision for shifted regimes beyond simple negative perturbations.
We perform this analysis on EXG and Weather, two high-NSI datasets where distribution shift is more pronounced.
% All variants are initialized from the same Stage-1 model and trained with the same learning rate, batch size, and number of epochs.

\vspace{1mm}
\noindent\textbf{Alignment objective.}
The upper block of Table~\ref{tab:objective_pair} compares different Stage-2 objectives. 
Diffusion loss reflects continued denoising training and tests whether improvements stem merely from additional training.
Contrastive loss represents non-reference-aware pairwise learning, and CRPS loss represents direct optimization of the empirical probabilistic forecasting score. 
% These alternatives cover three natural directions for Stage-2 adaptation: more diffusion training, pairwise separation, and metric-driven fine-tuning.

The results show that simply continuing training with diffusion loss is harmful under shift, degrading both CRPS and QICE. 
Contrastive loss can make use of the supervision from negative samples, but its improvement over Stage-1 is marginal. This suggests that simply enlarging the positive-negative gap is not sufficient: without a reference model, the update is weakly constrained and may drift excessively from the base forecaster.
CRPS loss directly optimizes the empirical forecast score and improves CRPS, but its sample-based score estimation introduces higher computational overhead.
In comparison, SHAPE achieves the best CRPS and QICE on both datasets without additional inference cost. This supports reference-aware preference alignment as a suitable Stage-2 objective for PTSF under distribution shift.

% Continued training with the denoising objective alone degrades CRPS, QICE, and IW90 on both datasets, suggesting that additional diffusion training by itself does not necessarily improve probabilistic forecasts under shift. Contrastive learning is more stable than continued training, but remains worse than CRPS-loss and SHAPE. This is consistent with its lack of a reference-aware constraint: it separates preferred and dispreferred trajectories using only the current model, without anchoring the update to the pretrained diffusion forecaster. In contrast, SHAPE uses a DPO-style margin relative to $\pi_{\mathrm{ref}}$, which corrects shift-related preferences while limiting excessive drift from the Stage-1 distribution. Direct CRPS optimization is competitive, especially on Weather, but SHAPE achieves the best overall balance, obtaining the lowest CRPS on EXG and comparable CRPS on Weather while producing consistently sharper prediction intervals.

\begin{table}[!tbp]
\centering
\caption{Analysis of alignment 
%obejctive 
objective 
and pair construction on 
the 
EXG and Weather datasets.}
\label{tab:objective_pair}
\renewcommand{\arraystretch}{1.06}
\setlength{\tabcolsep}{2.2pt}
\begin{tabular}{lcccc}
\toprule
\multirow{2}{*}{\textbf{Setting}}
& \multicolumn{2}{c}{\textbf{EXG}}
& \multicolumn{2}{c}{\textbf{Weather}} \\
\cmidrule(lr){2-3}
\cmidrule(lr){4-5}
& \textbf{CRPS$\downarrow$} & \textbf{QICE$\downarrow$}
& \textbf{CRPS$\downarrow$} & \textbf{QICE$\downarrow$} \\
\midrule
\hspace{0.25em} Stage-1
& \auxres{0.2316}{0.0057}
& \auxres{0.0383}{0.0075}
& \auxres{0.1981}{0.0062}
& \auxres{0.0367}{0.0088} \\
\midrule
\multicolumn{5}{l}{\textit{Alignment objective for Stage-2}} \\
\hspace{0.25em} Diffusion loss
& \auxres{0.2425}{0.0018}
& \auxres{0.0525}{0.0004}
& \auxres{0.2469}{0.0005}
& \auxres{0.0411}{0.0007} \\

\hspace{0.25em} Contrastive loss
& \auxres{0.2318}{0.0035}
& \auxres{0.0464}{0.0007}
& \auxres{0.2306}{0.0030}
& \auxres{0.0389}{0.0029} \\

\hspace{0.25em} CRPS loss
& \auxres{0.2274}{0.0019}
& \auxres{0.0415}{0.0019}
& \auxres{0.1928}{0.0003}
& \auxres{0.0320}{0.0002} \\
\midrule
\multicolumn{5}{l}{\textit{Pair construction for preference post-training}} \\
\hspace{0.25em} Random
& \auxres{0.2247}{0.0022}
& \auxres{0.0391}{0.0009}
& \auxres{0.1932}{0.0002}
& \auxres{0.0267}{0.0004} \\

\hspace{0.25em} Location-only
& \auxres{0.2281}{0.0004}
& \auxres{0.0416}{0.0014}
& \auxres{0.1956}{0.0004}
& \auxres{0.0307}{0.0002} \\

\hspace{0.25em} Scale-only
& \auxres{0.2274}{0.0002}
& \auxres{0.0421}{0.0012}
& \auxres{0.1930}{0.0003}
& \auxres{0.0325}{0.0004} \\
\midrule
\hspace{0.25em} \textbf{SHAPE (ours)}
& \textbf{0.2239}{\tiny\,\(\pm\)\,0.0020}
& \textbf{0.0356}{\tiny\,\(\pm\)\,0.0014}
& \textbf{0.1882}{\tiny\,\(\pm\)\,0.0001}
& \textbf{0.0265}{\tiny\,\(\pm\)\,0.0001} \\
\bottomrule
\end{tabular}

\vspace{1.5mm}
\begin{minipage}{0.98\columnwidth}
\footnotesize
\textit{Note:} Stage-1 is the frozen reference forecaster. Diffusion loss denotes continued denoising training; Contrastive loss denotes non-reference-aware preference learning; CRPS loss directly optimizes empirical CRPS. All training variants use the same Stage-1 initialization, learning rate, and training epochs. Random, Location, and Scale denote negative construction strategies for preference training. SHAPE is the full model.
\end{minipage}
\vspace{-3mm}
\end{table}

\begin{figure}[!tbp]
\centering
\subfloat[]{%
    \includegraphics[width=0.52\columnwidth]{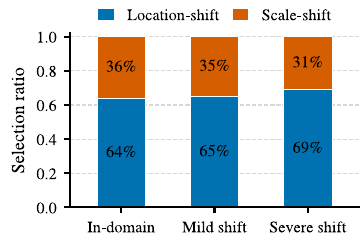}
    \label{fig:routing-sub}
}
\hfill
\subfloat[]{%
    \includegraphics[width=0.44\columnwidth]{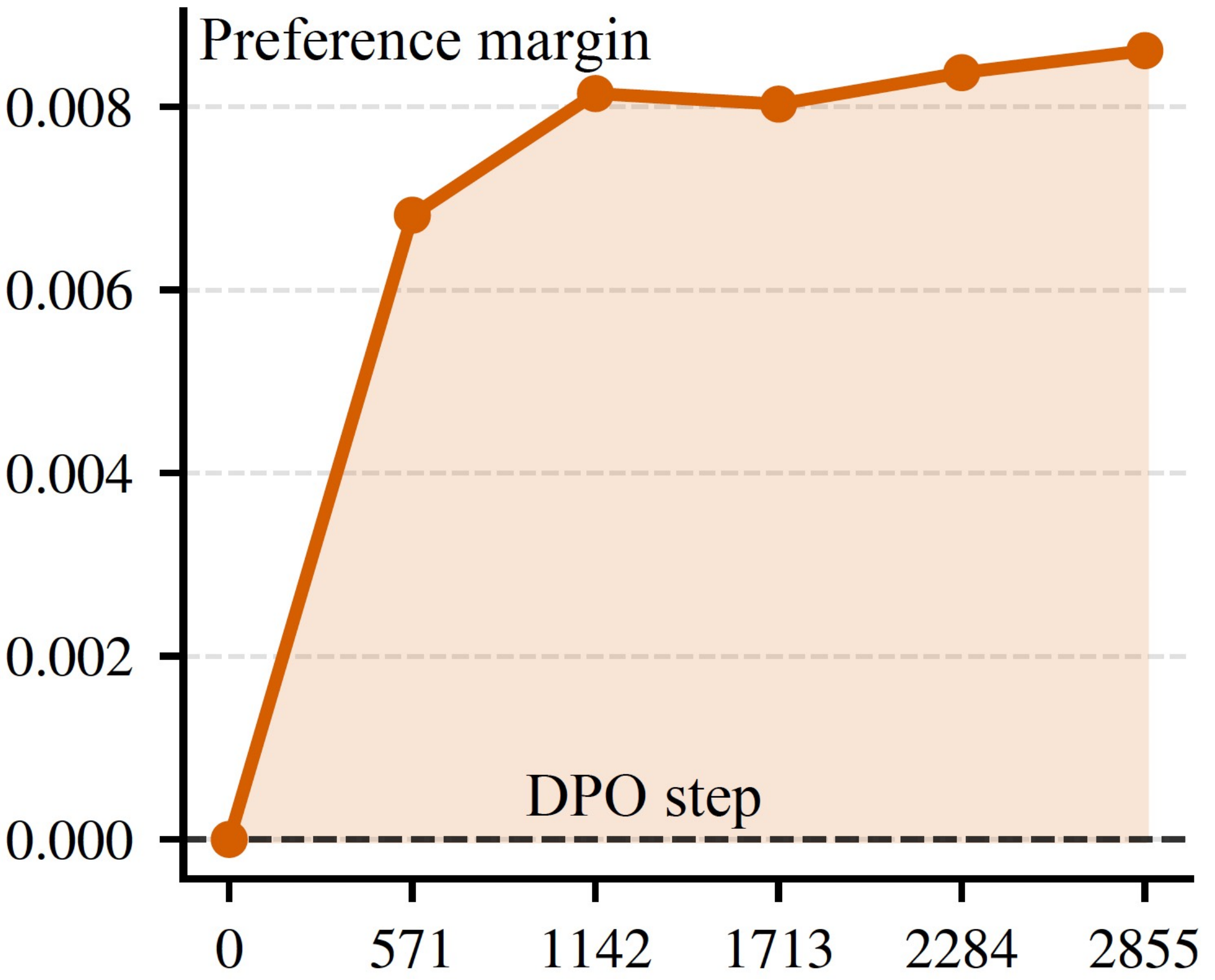}
    \label{fig:margin}
}
\caption{Behavior of SHAPE during training on the Weather dataset. 
(a) Selection ratios of location- and scale-shift samples across shift levels, showing SHAPE's adaptive use of shift-induced failure modes. 
(b) Preference margin over DPO training steps, where the increasing trend indicates stronger preference for the observed future over shift-aware alternatives.}
\label{fig:routing}
\vspace{-5mm}
\end{figure}

\vspace{1mm}
\noindent\textbf{Pair construction.}
Since preference alignment is sensitive to the quality of preference pairs~\cite{DBLP:journals/corr/abs-2508-18312}, the dispreferred samples must reflect meaningful forecasting failures rather than arbitrary deviations from the target.
Using the same preference alignment objective as SHAPE, the lower block of Table~\ref{tab:objective_pair} compares four construction strategies including random negatives, location-only negatives, scale-only negatives, and the full SHAPE construction.
The results show that random and single-direction negatives have limited effectiveness: location-only and scale-only variants do not consistently outperform random negatives, suggesting that real non-stationary windows rarely follow only one isolated failure mode.

Figure~\ref{fig:routing} further illustrates that SHAPE does not rely on a fixed perturbation type. It adaptively selects location- and scale-shift negatives across NSI groups, with the location-shift ratio increasing in the severe-shift regime. The increasing preference margin in Figure~\ref{fig:margin} suggests that the constructed pairs provide an effective signal during Stage-2 training.
Together, these results suggest that adaptive shift-aware pair construction provides more useful preference supervision than either unstructured negatives or a fixed perturbation type.
% Instead, both EXG and Weather use a mixture of location- and scale-shift negatives, with the location-shift ratio increasing under severe shift. This complements Table~\ref{tab:objective_pair}: loc-only and scale-only variants are brittle when used in isolation, while SHAPE benefits from adaptively routing between shift directions according to the local non-stationarity pattern.

% \wei{big space here}\\
\subsection{Component Ablation}
Table~\ref{tab:component_ablation} ablates the main components of SHAPE on EXG and Weather. 
The most pronounced degradation occurs when the diffusion reconstruction loss is removed, with CRPS increasing by 40.1\% and QICE rising from 0.0265 to 0.0746 on Weather.
Without preference alignment, Stage-2 degenerates into continued denoising training. Without the diffusion reconstruction loss, preference optimization loses the supervised constraint inherited from the pretrained forecaster.
This pattern indicates that the two terms are complementary: the DPO signal provides a shift-aware correction, while the reconstruction loss preserves the predictive structure learned in Stage-1.

The patch-wise signal and diffusion projection further improve the effectiveness of this alignment.
Replacing patch-wise supervision with a sequence-level objective weakens the gains, indicating that a single global preference label is insufficient for temporally localized shifts.
Removing diffusion projection also hurts performance, showing that structured shift candidates become more useful after being refined through the model's denoising process.
The ablation confirms that the improvements in SHAPE come from combining reference-aware preference alignment, diffusion anchoring, local patch-wise supervision, and trajectory-consistent pair construction.

\begin{table}[!tbp]
\centering
\caption{Ablation study on key components. Lower values indicate better performance.}
\label{tab:component_ablation}
\renewcommand{\arraystretch}{1.08}
\setlength{\tabcolsep}{1.1pt}
\begin{tabular}{@{}p{0.29\columnwidth}cccc@{}}
\toprule
\multirow{2}{*}{\textbf{Variant}}
& \multicolumn{2}{c}{\textbf{EXG}}
& \multicolumn{2}{c}{\textbf{Weather}} \\
\cmidrule(lr){2-3}
\cmidrule(l){4-5}
& \textbf{CRPS$\downarrow$} & \textbf{QICE$\downarrow$}
& \textbf{CRPS$\downarrow$} & \textbf{QICE$\downarrow$} \\
\midrule
Full model (SHAPE)
& \best{0.2239}{0.0020}
& \best{0.0356}{0.0014}
& \best{0.1882}{0.0001}
& \best{0.0265}{0.0001} \\

w/o Pref. align.
& \auxres{0.2425}{0.0018}
& \auxres{0.0525}{0.0004}
& \auxres{0.2469}{0.0005}
& \auxres{0.0411}{0.0007} \\

w/o Diff. anchor
& \auxres{0.2590}{0.0140}
& \auxres{0.0519}{0.0062}
& \auxres{0.2637}{0.0072}
& \auxres{0.0746}{0.0012} \\

w/o Patch-wise signal
& \auxres{0.2308}{0.0024}
& \auxres{0.0419}{0.0012}
& \auxres{0.1928}{0.0002}
& \auxres{0.0274}{0.0004} \\

w/o Diff. Proj.
& \auxres{0.2346}{0.0009}
& \auxres{0.0386}{0.0016}
& \auxres{0.1934}{0.0002}
& \auxres{0.0270}{0.0001} \\
\bottomrule
\end{tabular}

\vspace{1.5mm}
\begin{minipage}{0.98\columnwidth}
\footnotesize
\textit{Note:} Pref. Align., Diff. Anchor, Patch Signal, and Diff. Proj. denote preference alignment, the Stage-2 denoising loss, patch-wise preference weighting, and SDEdit-based projection of shift candidates to the diffusion forecasting manifold, respectively; ``w/o'' removes the corresponding component.
\end{minipage}
\vspace{-3mm}
\end{table}

\subsection{Distributional Visualization and Case Study}
\begin{figure}[!tbp]
\centering
\subfloat[]{%
    \includegraphics[width=0.39\columnwidth]{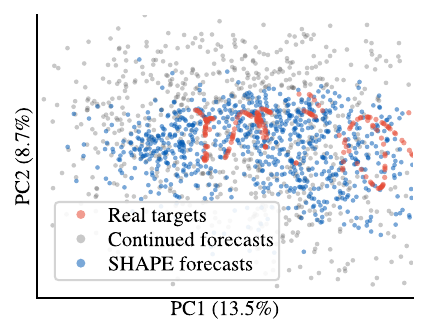}
    \label{fig:weather_pca}
}
\vspace{1mm}
\subfloat[]{%
    \includegraphics[width=0.57\columnwidth]{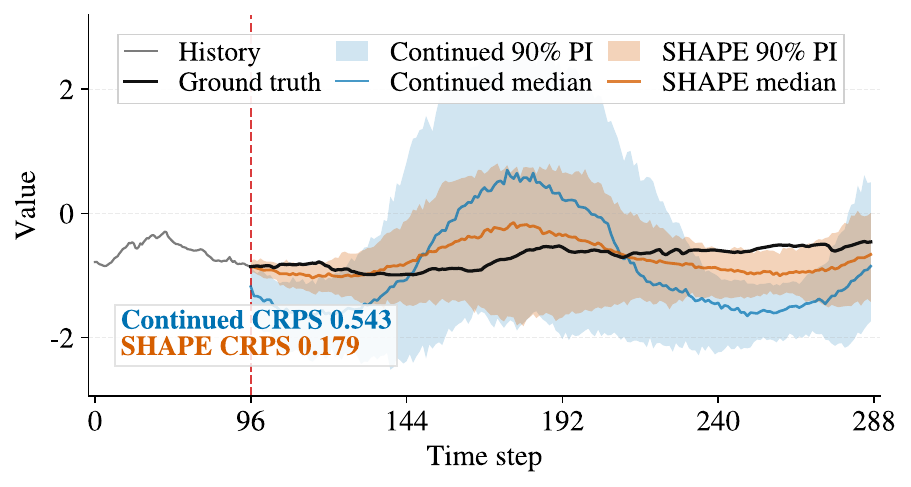}
    \label{fig:weather_case}
}
\caption{Qualitative analysis on Weather severe-shift windows. 
(a) PCA visualization of real targets and generated forecasts under a shared PCA space. (b) Representative forecasting case with predictive median and 90\% interval.}
\label{fig:distributional_visualization}
\vspace{-3mm}
\end{figure}

We qualitatively examine whether SHAPE changes the forecast distribution in the intended direction under severe distribution shift. 
Figure~\ref{fig:weather_pca} visualizes generated forecasts and real Weather targets using a shared PCA space fitted jointly to real and generated trajectories. Compared with continued training, SHAPE shows better overlap with the real target cloud, indicating better distributional alignment in the dominant trajectory-level variation directions. This supports the quantitative results in Section~\ref{shift_analysis}, where the largest gains appear on shifted windows.

Figure~\ref{fig:weather_case} shows a representative case study on Weather. The continued-training model produces a wider and less targeted predictive distribution, while SHAPE places its predictive median closer to the observed future and yields a sharper 90\% prediction interval around the real trajectory. This example illustrates the expected effect of shift-aware preference alignment: rather than simply increasing uncertainty under distribution shift, SHAPE adjusts the predictive distribution toward futures that better match the shifted target behavior.

\subsection{Backbone Generalization}

To verify that SHAPE is not tied to a specific diffusion forecaster, we apply the same alignment procedure to two representative backbones: D$^3$U~\cite{DBLP:conf/iclr/LiZYLZ025} and NsDiff~\cite{DBLP:conf/icml/YeXG25}. Table~\ref{tab:shape_plug_in} reports results on the Weather and EXG datasets. Adding SHAPE consistently reduces CRPS for both backbones and both datasets. The gain is larger on D$^3$U, where SHAPE substantially improves both CRPS and QICE, but NsDiff also benefits from the same alignment procedure, especially on EXG. These results show that SHAPE can serve as a plug-in preference alignment framework for conditional diffusion forecasters, rather than a backbone-specific modification.

\begin{table}[!t]
\centering
\caption{Effect of applying SHAPE to different diffusion forecasters. Lower values indicate better performance.}
\label{tab:shape_plug_in}
\renewcommand{\arraystretch}{1.08}
\setlength{\tabcolsep}{2.2pt}
\begin{tabular}{@{}lcccc@{}}
\toprule
\multirow{2}{*}{\textbf{Method}}
& \multicolumn{2}{c}{\textbf{EXG}}
& \multicolumn{2}{c}{\textbf{Weather}} \\
\cmidrule(lr){2-3}
\cmidrule(l){4-5}
& \textbf{CRPS$\downarrow$} & \textbf{QICE$\downarrow$}
& \textbf{CRPS$\downarrow$} & \textbf{QICE$\downarrow$} \\
\midrule
D$^3$U
& \auxres{0.2316}{0.0057}
& \auxres{0.0383}{0.0075}
& \auxres{0.1981}{0.0062}
& \auxres{0.0367}{0.0088} \\

D$^3$U+SHAPE
& \auxres{0.2239}{0.0020}
& \auxres{0.0356}{0.0014}
& \auxres{0.1882}{0.0001}
& \auxres{0.0265}{0.0001} \\

NsDiff
& \auxres{0.2438}{0.0130}
& \auxres{0.0408}{0.0049}
& \auxres{0.2486}{0.0031}
& \auxres{0.0425}{0.0032} \\

NsDiff+SHAPE
& \auxres{0.2305}{0.0001}
& \auxres{0.0405}{0.0003}
& \auxres{0.2350}{0.0000}
& \auxres{0.0389}{0.0001} \\
\bottomrule
\end{tabular}

\vspace{1.5mm}
\begin{minipage}{0.98\columnwidth}
\footnotesize
\noindent\textit{Note:} Results are reported as mean $\pm$ standard deviation. Bold indicates the best result for each dataset and metric.
\end{minipage}
\end{table}

\subsection{Parameter Sensitivity}
\label{sec:sub_hp}
\begin{figure}[!tbp]
\centering
\captionsetup[subfloat]{captionskip=0pt}

\subfloat[]{%
    \includegraphics[width=0.44\columnwidth]{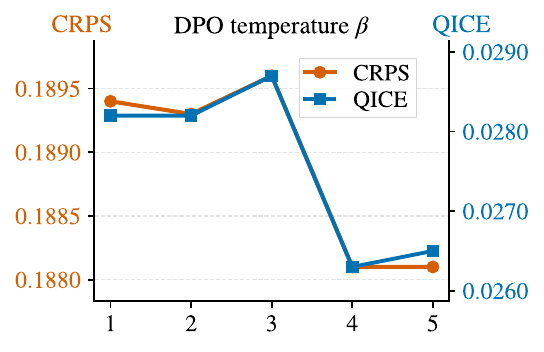}
    \label{fig:param_beta}
}
\hfill
\subfloat[]{%
    \includegraphics[width=0.44\columnwidth]{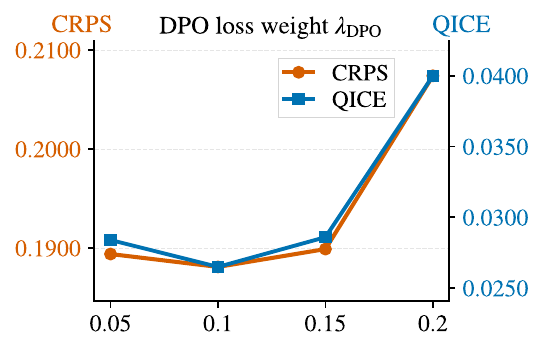}
    \label{fig:param_lambda}
}

\vspace{-1.2mm}

\subfloat[]{%
    \includegraphics[width=0.44\columnwidth]{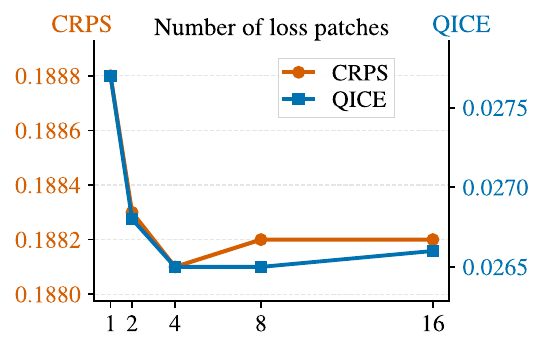}
    \label{fig:param_patches}
}
\hfill
\subfloat[]{%
    \includegraphics[width=0.44\columnwidth]{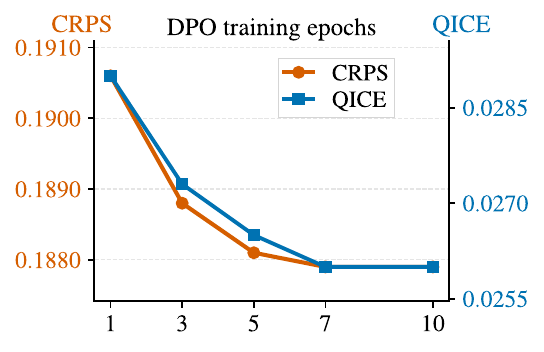}
    \label{fig:param_sdedit}
}

\caption{Parameter sensitivity of SHAPE on Weather. 
(a) DPO temperature $\beta$; 
(b) preference loss weight $\lambda_{\mathrm{DPO}}$; 
(c) number of loss patches $N$; 
(d) number of Stage-2 training epochs. Lower CRPS and QICE are better.}
\label{fig:param_sensitivity}
\vspace{-5mm}
\end{figure}

Using Weather as a representative high-NSI dataset, we examine SHAPE's sensitivity to $\beta$, $\lambda_{\mathrm{DPO}}$, the number of loss patches $N$, and the number of Stage-2 epochs in Figure~\ref{fig:param_sensitivity}.
We vary one parameter at a time while fixing the others at their default values. These parameters interact through the objective: near zero margin, the preference-gradient magnitude scales with $\beta\lambda_{\mathrm{DPO}}$, while a larger $N$ yields finer but potentially noisier local margins. Thus, strong preference updates on fine-grained patches may amplify local noise.
The results show that SHAPE is relatively insensitive to $\beta$ and $N$ within the tested ranges, whereas $\lambda_{\mathrm{DPO}}$ favors a moderate value. In particular, $\lambda_{\mathrm{DPO}}=0.1$ achieves the lowest CRPS and QICE, whereas an overly large preference weight degrades both metrics. The improvement from $N=1$ to patch-wise settings further supports the use of local preference signals. 
Based on these results, we set $\beta=5$, $\lambda_{\mathrm{DPO}}=0.1$, $N=4$, and $5$ Stage-2 epochs by default.

We also measure the Stage-2 training overhead on Weather. SHAPE increases the average Stage-2 epoch time from 53.8 s for continued denoising to 111.3 s due to reference-aware scoring and preference-pair construction, but adds no inference cost. By comparison, direct CRPS optimization requires 285.9 s per epoch and 3.31 GB of peak memory versus 1.51 GB for SHAPE, demonstrating SHAPE's greater efficiency.

\section{Conclusion}
In this work, we propose SHAPE, a shift-aware preference alignment framework for diffusion-based PTSF that supplements standard denoising objectives with explicit preference supervision to address distribution shift.
% In this work, we propose SHAPE, a shift-aware preference alignment framework for diffusion-based PTSF. SHAPE reframes the dsitribution shift problem in PTSF from a preference-optimization perspective, where standard denoising objectives provide no explicit signal to discourage shift-induced failure patterns.
% We propose SHAPE, a shift-aware preference alignment framework that reframes this problem from a preference-optimization perspective. 
SHAPE constructs preference pairs from shift-induced failure modes, refines them along the denoising trajectory, and optimizes a patch-wise Diffusion-DPO objective weighted by local non-stationarity. 
Experiments on nine benchmarks demonstrate improved probabilistic forecasting performance, especially in high-shift regimes.
% Ablation studies also verify the contribution of each key component of SHAPE. 
A limitation of SHAPE is that 
%currently 
it currently addresses only location and scale shifts; extending preference construction to shape distortions and causal temporal shifts therefore remains a promising future direction.
\section*{Acknowledgment}
The work is supported by the Australian Research Council Early Career Industry Fellowship (IE230100119).
\bibliographystyle{IEEEtran}
\bibliography{IEEEabrv,references}

\begin{thebibliography}{10}
\providecommand{\url}[1]{#1}
\csname url@samestyle\endcsname
\providecommand{\newblock}{\relax}
\providecommand{\bibinfo}[2]{#2}
\providecommand{\BIBentrySTDinterwordspacing}{\spaceskip=0pt\relax}
\providecommand{\BIBentryALTinterwordstretchfactor}{4}
\providecommand{\BIBentryALTinterwordspacing}{\spaceskip=\fontdimen2\font plus
\BIBentryALTinterwordstretchfactor\fontdimen3\font minus \fontdimen4\font\relax}
\providecommand{\BIBforeignlanguage}[2]{{%
\expandafter\ifx\csname l@#1\endcsname\relax
\typeout{** WARNING: IEEEtran.bst: No hyphenation pattern has been}%
\typeout{** loaded for the language `#1'. Using the pattern for}%
\typeout{** the default language instead.}%
\else
\language=\csname l@#1\endcsname
\fi
#2}}
\providecommand{\BIBdecl}{\relax}
\BIBdecl

\bibitem{liu2025towards}
Y.~Liu, S.~Zhong, G.~Luo, W.~Ruan, and Y.~Liang, ``{Towards Multi-Scenario Forecasting of Building Electricity Loads with Multimodal Data},'' in \emph{Proc. of the ACM MM'25}, 2025.

\bibitem{an2025spatio}
Y.~An, Z.~Li, X.~Li, W.~Liu, X.~Yang, H.~Sun, M.~Chen, Y.~Zheng, and Y.~Gong, ``{Spatio-Temporal Multivariate Probabilistic Modeling for Traffic Prediction},'' \emph{IEEE Trans. Knowl. Data Eng.}, vol.~37, no.~5, pp. 2986--3000, 2025.

\bibitem{price2025probabilistic}
I.~Price, A.~Sanchez{-}Gonzalez, F.~Alet, T.~R. Andersson, A.~El{-}Kadi, D.~Masters, T.~Ewalds, J.~Stott, S.~Mohamed, P.~Battaglia, R.~Lam, and M.~Willson, ``{Probabilistic Weather Forecasting with Machine Learning},'' \emph{Nature}, vol. 637, no. 8044, pp. 84--90, 2025.

\bibitem{liu2025diffugc}
B.~Liu, H.~Li, and S.~Hong, ``{DiffuGC: Diffusion Model Can Help Discover Granger Causality from Interventional Time Series},'' in \emph{Proc. of the ICDM'25}, 2025.

\bibitem{tang2025empowering}
J.~Tang, S.~Chen, C.~Gong, J.~Zhang, and D.~Tao, ``{Empowering Large Language Models for Time Series Forecasting with Patterns and Semantics},'' in \emph{Proc. of the ICDM'25}, 2025.

\bibitem{DBLP:journals/csur/YangJWZLMWLYXPW26}
Y.~Yang, M.~Jin, H.~Wen, C.~Zhang, Y.~Liang, L.~Ma, Y.~Wang, C.~Liu, B.~Yang, Z.~Xu, S.~Pan, and Q.~Wen, ``{A Survey on Diffusion Models for Time Series and Spatio-Temporal Data},'' \emph{ACM Comput. Surv.}, vol.~58, no.~8, pp. 1--39, 2026.

\bibitem{DBLP:conf/iclr/YuanQ24}
X.~Yuan and Y.~Qiao, ``{Diffusion-TS: Interpretable Diffusion for General Time Series Generation},'' in \emph{Proc. of the ICLR'24}, 2024.

\bibitem{DBLP:conf/icml/LiuWHL0BX25}
P.~Liu, B.~Wu, Y.~Hu, N.~Li, T.~Dai, J.~Bao, and S.~Xia, ``{TimeBridge: Non-Stationarity Matters for Long-term Time Series Forecasting},'' in \emph{Proc. of the ICML'25}, 2025.

\bibitem{DBLP:conf/aaai/KimKMY25}
H.~Kim, S.~Kim, J.~Mok, and S.~Yoon, ``{Battling the Non-Stationarity in Time Series Forecasting via Test-time Adaptation},'' in \emph{Proc. of the AAAI'25}, 2025.

\bibitem{tayal2024exotst}
K.~Tayal, A.~Renganathan, X.~Jia, V.~Kumar, and D.~Lu, ``{ExoTST: Exogenous-Aware Temporal Sequence Transformer for Time Series Prediction},'' in \emph{Proc. of the ICDM'24}, 2024.

\bibitem{DBLP:conf/icdm/NaKK25}
D.~Na, J.~Kang, and J.~Kwon, ``{Towards Generalizable Time Series Forecasting Via IB-Regularized Transformer-Diffusion},'' in \emph{Proc. of the ICDM'25}, 2025.

\bibitem{DBLP:conf/icml/YeXG25}
W.~Ye, Z.~Xu, and N.~Gui, ``{Non-Stationary Diffusion For Probabilistic Time Series Forecasting},'' in \emph{Proc. of the ICML'25}, 2025.

\bibitem{DBLP:conf/iclr/LiZYLZ025}
Q.~Li, Z.~Zhang, L.~Yao, Z.~Li, T.~Zhong, and Y.~Zhang, ``{Diffusion-based Decoupled Deterministic and Uncertain Framework for Probabilistic Multivariate Time Series Forecasting},'' in \emph{Proc. of the ICLR'25}, 2025.

\bibitem{DBLP:conf/iclr/ShenCK24}
L.~Shen, W.~Chen, and J.~T. Kwok, ``{Multi-Resolution Diffusion Models for Time Series Forecasting},'' in \emph{Proc. of the ICLR'24}, 2024.

\bibitem{ding2026simdiff}
H.~Ding, X.~Wang, T.~Zhou, and T.~Yao, ``{SimDiff: Simpler Yet Better Diffusion Model for Time Series Point Forecasting},'' in \emph{Proc. of the AAAI'26}, 2026.

\bibitem{rishi2025conditional}
J.~Rishi, G.~Mothish, and D.~Subramani, ``{Conditional Diffusion Model with Nonlinear Data Transformation for Time Series Forecasting},'' in \emph{Proc. of the ICML'25}, 2025.

\bibitem{zhangmmpd}
Y.~Zhang, W.~Hu, J.~Zheng, L.~Pan, and J.~Yan, ``{MMPD: Diverse Time Series Forecasting via Multi-Mode Patch Diffusion Loss},'' in \emph{Proc. of the ICLR'26}, 2026.

\bibitem{li2026ccdm}
S.~Li, Y.~Chen, and H.~Xiong, ``{CCDM: Channel-Aware Contrastive Conditional Diffusion for Multivariate Probabilistic Forecasting},'' \emph{IEEE Trans. Artif. Intell.}, pp. 1--14, 2026.

\bibitem{DBLP:conf/nips/RafailovSMMEF23}
R.~Rafailov, A.~Sharma, E.~Mitchell, C.~D. Manning, S.~Ermon, and C.~Finn, ``{Direct Preference Optimization: Your Language Model is Secretly a Reward Model},'' in \emph{Proc. of the NeurIPS'23}, 2023.

\bibitem{DBLP:conf/icml/RasulSSV21}
K.~Rasul, C.~Seward, I.~Schuster, and R.~Vollgraf, ``{Autoregressive Denoising Diffusion Models for Multivariate Probabilistic Time Series Forecasting},'' in \emph{Proc. of the ICML'21}, 2021.

\bibitem{DBLP:conf/nips/TashiroSSE21}
Y.~Tashiro, J.~Song, Y.~Song, and S.~Ermon, ``{CSDI: Conditional Score-based Diffusion Models for Probabilistic Time Series Imputation},'' in \emph{Proc. of the NeurIPS'21}, 2021.

\bibitem{DBLP:conf/icml/ShenK23}
L.~Shen and J.~T. Kwok, ``{Non-autoregressive Conditional Diffusion Models for Time Series Prediction},'' in \emph{Proc. of the ICML'23}, 2023.

\bibitem{DBLP:conf/iclr/FanW0HL024}
X.~Fan, Y.~Wu, C.~Xu, Y.~Huang, W.~Liu, and J.~Bian, ``{MG-TSD: Multi-Granularity Time Series Diffusion Models with Guided Learning Process},'' in \emph{Proc. of the ICLR'24}, 2024.

\bibitem{DBLP:conf/icdm/EskandariNasabHB25}
M.~EskandariNasab, S.~M. Hamdi, and S.~F. Boubrahimi, ``{TIMED: Adversarial and Autoregressive Refinement of Diffusion-Based Time Series Generation},'' in \emph{Proc. of the ICDM'25}, 2025.

\bibitem{DBLP:conf/iclr/KimKTPCC22}
T.~Kim, J.~Kim, Y.~Tae, C.~Park, J.~Choi, and J.~Choo, ``{Reversible Instance Normalization for Accurate Time-Series Forecasting against Distribution Shift},'' in \emph{Proc. of the ICLR'22}, 2022.

\bibitem{DBLP:conf/nips/LiuWWL22}
Y.~Liu, H.~Wu, J.~Wang, and M.~Long, ``{Non-Stationary Transformers: Exploring the Stationarity in Time Series Forecasting},'' in \emph{Proc. of the NeurIPS'22}, 2022.

\bibitem{DBLP:conf/nips/WuXWL21}
H.~Wu, J.~Xu, J.~Wang, and M.~Long, ``{Autoformer: Decomposition Transformers with Auto-Correlation for Long-Term Series Forecasting},'' in \emph{Proc. of the NeurIPS'21}, 2021.

\bibitem{DBLP:conf/icml/ZhouMWW0022}
T.~Zhou, Z.~Ma, Q.~Wen, X.~Wang, L.~Sun, and R.~Jin, ``{FEDformer: Frequency Enhanced Decomposed Transformer for Long-term Series Forecasting},'' in \emph{Proc. of the ICML'22}, 2022.

\bibitem{li2024transformer}
Y.~Li, W.~Chen, X.~Hu, B.~Chen, B.~Sun, and M.~Zhou, ``{Transformer-Modulated Diffusion Models for Probabilistic Multivariate Time Series Forecasting},'' in \emph{Proc. of the ICLR'24}, 2024.

\bibitem{DBLP:conf/nips/Lee0P24}
S.~Lee, K.~Lee, and T.~Park, ``{ANT: Adaptive Noise Schedule for Time Series Diffusion Models},'' in \emph{Proc. of the NeurIPS'24}, 2024.

\bibitem{DBLP:journals/corr/abs-2509-20928}
Y.~Yang, S.~Chen, P.~Hu, Z.~Shen, Y.~Zhang, Z.~Sun, S.~Li, Z.~Chen, and K.~Fukumizu, ``{Conditionally Whitened Generative Models for Probabilistic Time Series Forecasting},'' in \emph{Proc. of the ICLR'26}, 2026.

\bibitem{DBLP:conf/cvpr/WallaceDRZLPEXJ24}
B.~Wallace, M.~Dang, R.~Rafailov, L.~Zhou, A.~Lou, S.~Purushwalkam, S.~Ermon, C.~Xiong, S.~Joty, and N.~Naik, ``{Diffusion Model Alignment Using Direct Preference Optimization},'' in \emph{Proc. of the CVPR'24}, 2024.

\bibitem{ho2020denoising}
J.~Ho, A.~Jain, and P.~Abbeel, ``{Denoising Diffusion Probabilistic Models},'' in \emph{Proc. of the NeurIPS'20}, 2020.

\bibitem{bradley1952rank}
R.~A. Bradley and M.~E. Terry, ``{Rank Analysis of Incomplete Block Designs: the Method of Paired Comparisons},'' \emph{Biometrika}, vol.~39, no. 3-4, pp. 324--345, 1952.

\bibitem{DBLP:conf/icml/ChowdhuryKN24}
S.~R. Chowdhury, A.~Kini, and N.~Natarajan, ``{Provably Robust DPO: Aligning Language Models with Noisy Feedback},'' in \emph{Proc. of the ICML'24}, 2024.

\bibitem{DBLP:journals/corr/abs-2508-18312}
Y.~Pan, Z.~Cai, H.~Zhong, G.~Chen, and C.~Wang, ``{What Matters in Data for DPO?}'' in \emph{Proc. of the NeurIPS'25}, 2025.

\bibitem{mengsdedit}
C.~Meng, Y.~He, Y.~Song, J.~Song, J.~Wu, J.~Zhu, and S.~Ermon, ``{SDEdit: Guided Image Synthesis and Editing with Stochastic Differential Equations},'' in \emph{Proc. of the ICLR'22}, 2022.

\bibitem{haoyietal-informer-2021}
H.~Zhou, S.~Zhang, J.~Peng, S.~Zhang, J.~Li, H.~Xiong, and W.~Zhang, ``{Informer: Beyond Efficient Transformer for Long Sequence Time-Series Forecasting},'' in \emph{Proc. of the AAAI'21}, 2021.

\bibitem{DBLP:conf/sigir/LaiCYL18}
G.~Lai, W.~Chang, Y.~Yang, and H.~Liu, ``{Modeling Long- and Short-Term Temporal Patterns with Deep Neural Networks},'' in \emph{Proc. of the SIGIR'18}, 2018.

\bibitem{matheson1976scoring}
J.~E. Matheson and R.~L. Winkler, ``{Scoring Rules for Continuous Probability Distributions},'' \emph{Manag. Sci.}, vol.~22, no.~10, pp. 1087--1096, 1976.

\bibitem{han2022card}
X.~Han, H.~Zheng, and M.~Zhou, ``{CARD: Classification and Regression Diffusion Models},'' in \emph{Proc. of the NeurIPS'22}, 2022.

\bibitem{DBLP:conf/nips/0011ZB0L022}
C.~Lu, Y.~Zhou, F.~Bao, J.~Chen, C.~Li, and J.~Zhu, ``{DPM-Solver: A Fast ODE Solver for Diffusion Probabilistic Model Sampling in Around 10 Steps},'' in \emph{Proc. of the NeurIPS'22}, 2022.

\end{thebibliography}

\end{document}